\documentclass[10pt,twocolumn,letterpaper]{article}

\usepackage[pagenumbers]{cvpr}

\usepackage{cuted}      
\usepackage{currfile}   
\usepackage{caption}
\usepackage{graphicx}
\usepackage{microtype}
\usepackage{amsmath}
\usepackage{amssymb}
\usepackage{booktabs}
\usepackage{multirow}
\usepackage{array}
\usepackage{xcolor}
\usepackage{colortbl}  
\usepackage{xspace}

\newcommand{\ours}{StepGauss\xspace}
\newcommand{\G}{\mathcal{G}}

\definecolor{cvprblue}{rgb}{0.21,0.49,0.74}
\usepackage[pagebackref,breaklinks,colorlinks,allcolors=cvprblue]{hyperref}

\hypersetup{
    pdftitle={StepGauss: Reconstructing Evolving 3D Scenes from Egocentric Videos},
    pdfauthor={Zitong Huang, Ziwei Chen, Jinbao Wang, Feng Zheng}
}

\title{StepGauss: Reconstructing Evolving 3D Scenes\\from Egocentric Videos}

\author{Zitong Huang$^{1}$ \quad Ziwei Chen$^{2}$ \quad Jinbao Wang$^{3}$ \quad Feng Zheng$^{1}$\\ $^{1}$Southern University of Science and Technology\\ $^{2}$Harbin Institute of Technology \quad $^{3}$Shenzhen University}

\begin{document}
\maketitle
\begin{strip}
\centering
\includegraphics[width=0.88\linewidth]{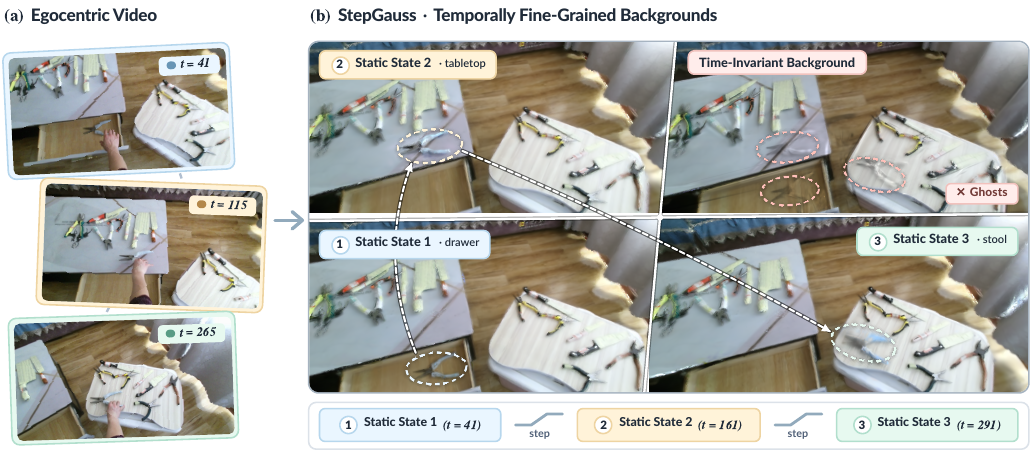}
\captionsetup{hypcap=false}
\captionof{figure}{\textbf{\ours decomposes a monocular egocentric video into a camera-frame deformable foreground and temporally fine-grained backgrounds.} Given casual egocentric frames \textbf{(a)} in which a hand moves a pair of pliers from a drawer to a tabletop and then onto a stool without event timestamp annotations, \ours recovers temporally fine-grained backgrounds \textbf{(b)} whose opacity steps across static intervals. Rendered from one locked held-out viewpoint ($c=223$) across static states, \ours places the pliers cleanly in each static state while excluding the moving hand, whereas a time-invariant background (top-right) leaves translucent ghosts across the static states.}
\captionsetup{hypcap=true}
\label{fig:teaser}
\end{strip}

\begin{abstract}
Reconstructing evolving 3D scenes from egocentric videos remains challenging, as frequent human--object interactions under rapid camera motion not only introduce transient dynamics, but also continuously alter the surrounding environment. Foreground--background decomposition methods tackle unannotated monocular videos by decoupling transient motion into a deformable foreground and assigning persistent geometry to a 3D background, enabling both distractor-free scene reconstruction and coherent dynamic modeling. However, existing decomposition methods assume a single time-invariant background shared across the entire video, overlooking how the 3D scene evolves as objects are rearranged. Because a time-invariant background cannot reconcile conflicting states of an evolving scene across different timestamps, geometry from distinct moments simultaneously lingers in the background, compromising accurate scene reconstruction and foreground--background motion separation. To this end, we propose \ours, which reconstructs evolving 3D scenes within a unified foreground--background decomposition framework by modeling a temporally fine-grained 3D background. Building on the observation that human interactions transition an evolving environment between discrete static states, \ours pairs a camera-frame deformable foreground with a temporally fine-grained background that captures each static state. Each background Gaussian retains time-independent geometry and color to maintain multi-view consistency, modulating only its opacity across globally shared adaptive step boundaries. Extensive experiments on egocentric videos from HOI4D and EPIC-KITCHENS demonstrate that \ours outperforms state-of-the-art methods in held-out scene reconstruction, temporally fine-grained background fidelity, and foreground--background decomposition.
\end{abstract}

\section{Introduction}
\label{sec:intro}

First-person cameras record a wearer actively interacting with everyday spaces~\cite{damen2022rescaling,grauman2022ego4d,liu2022hoi4d,tschernezki2023epicfields}---picking up, relocating, and putting down objects while their hands move across the view. Accordingly, an egocentric video does not capture a single fixed background behind moving hands, but an \emph{evolving} 3D scene intertwined with active foreground motion. If we could cleanly separate the active foreground from the underlying 3D scene at any instant in such a video, everyday human recordings could be repurposed directly---for instance, replacing a wearer's hands with a robotic arm to scale up training data for vision--language--action (VLA) models.

In this work, we explore this problem of separating active foregrounds and reconstructing evolving 3D backgrounds directly from monocular egocentric videos. Earlier approaches tackle foreground removal in 2D via segmentation masks and video inpainting, which lack 3D geometric constraints and struggle to stay consistent across viewpoints and time. We can now revisit this problem with neural rendering and 3D Gaussian Splatting (3DGS)~\cite{mildenhall2020nerf,kerbl2023gs}, inspired by distractor-free reconstruction~\cite{martin2021nerfw,sabour2023robustnerf,ren2024onthego,sabour2024spotless,kulhanek2024wildgaussians} and 3D foreground--background decomposition~\cite{wu2022d2nerf,tschernezki2021neuraldiff,tschernezki2025lmf,wang2025degauss} such as NeuralDiff and DeGauss, which factor out transient occluders directly in 3D to recover photorealistic, multi-view consistent backgrounds and support clean novel-view rendering. However, these methods assume a single time-invariant 3D background across the entire video, which works well when moving actors merely pass through a fixed space, but breaks down once the wearer rearranges objects in the scene. Distractor-free methods discard moved objects as outliers, while decomposition methods such as NeuralDiff and DeGauss cannot reconcile conflicting states within one static background---leaving translucent ghosts at past locations (\cref{fig:teaser}) and forcing the foreground to cover ghosts or absorb resting objects, which corrupts separation itself (\cref{fig:masks}).

Allowing the 3D scene to vary over time does not readily solve this problem either. Dynamic 4D reconstruction~\cite{wu2024fourdgs,yang2024deformable,wang2025shape,lei2025mosca} drops the static assumption in favor of continuous 3D deformation, but sparse monocular egocentric viewpoints~\cite{gao2022dycheck} leave continuous motion severely under-constrained; these methods typically rely on optical flow, depth, or as-rigid-as-possible (ARAP) priors, yet still degrade multi-view consistency on stationary surfaces and entangle moving hands with persistent changes. Scene updating~\cite{galappaththige2025mv3dcd,galappaththige2026oscd,ackermann2025clsplats,zeng2025gaussianupdate,lin2023neusc,wang2026chronogs,kim2026ltgs} and state-tracked reconstruction~\cite{zhang2025egogaussian,liu2023hosnerf} instead model discrete changes, but expect separate static captures before and after each rearrangement---implicitly assuming known transition times and distraction-free views---or manual annotations of interaction boundaries, neither of which is available in raw continuous egocentric videos.

Instead, we seek a unified representation that recovers an evolving 3D background across discrete object states while separating the active foreground at every frame, jointly optimized without transition timestamps. Our key insight is that reconstructing an evolving egocentric scene does not require the background to track or deform 3D geometry. Once a deformable foreground absorbs the continuous motion of hands and carried objects, persistent background evolution reduces to localized visibility toggling of fixed 3D geometry---turning vacated primitives off and newly occupied ones on. Because the foreground explains the moving object during manipulation, globally shared switch boundaries can align through image reconstruction losses without transition labels, while hand--object contact cues pinpoint which objects may change and which regions are hands. Building on the 3DGS decomposition of DeGauss~\cite{wang2025degauss}, we propose \ours. Its world-frame background keeps every Gaussian's geometry and color time-independent while modulating only its opacity across globally shared, adaptive hard step boundaries. To localize these switches, we lift 2D hand--object contact masks~\cite{su2026interformer} onto the 3D Gaussians as per-primitive probabilities that softly gate background opacity steps and prune hand Gaussians. Paired with this background, a camera-frame deformable foreground inspired by NeuralDiff~\cite{tschernezki2021neuraldiff} captures transient hands and carried objects while rendering probabilistic composition masks. In summary, our contributions are:
\begin{itemize}
    \item To the best of our knowledge, \ours is the first 3DGS framework to jointly reconstruct evolving 3D backgrounds and separate active foregrounds from unannotated monocular egocentric videos, recovering clean backgrounds at every state without transition timestamps or 4D motion priors.
    \item We introduce contact-gated, globally shared adaptive opacity steps over time-independent world-frame Gaussians. This resolves the conflicting geometry states across time in existing methods without sacrificing multi-view consistency, preventing static regions from absorbing transient foreground motion.
    \item We achieve state-of-the-art performance on nine egocentric clips from HOI4D~\cite{liu2022hoi4d} and EPIC-KITCHENS~\cite{damen2022rescaling}, rendering ghost-free evolving backgrounds across static states from novel viewpoints while cleanly isolating active hands and manipulated objects in the foreground.
\end{itemize}

\section{Related Work}
\label{sec:related}

\paragraph{Distractor-free reconstruction.}
Distractor-free reconstruction aims to recover a static 3D scene from captures that also contain moving people and objects, which violate the static-scene assumption of radiance fields~\cite{mildenhall2020nerf} and Gaussian splatting~\cite{kerbl2023gs}. Robust methods down-weight the distractors as outliers, with transient heads, robust losses or uncertainties predicted from pre-trained features~\cite{martin2021nerfw,sabour2023robustnerf,ren2024onthego,kulhanek2024wildgaussians,sabour2024spotless}, while decomposition methods model them with a separate time-varying component~\cite{wu2022d2nerf}. However, both assume that the persistent part of the scene stays fixed during the capture, which no longer holds once an object is moved. In contrast, \ours keeps an explicit model of the distractors and relaxes the time-invariant background to a temporally fine-grained one.

\paragraph{Scene change detection and update.}
Scene change detection aims to find where a scene has changed between captures taken at different times, and scene update revises the scene representation accordingly. Early methods compare two images of the scene~\cite{cho2025zeroshot,kim2025gescd}, while recent methods represent the pre-change scene in 3D and compare it with post-change images from unconstrained viewpoints, offline or online~\cite{lu2024gscd,galappaththige2025mv3dcd,galappaththige2026oscd}. Update methods revise a Gaussian scene from later captures or reconstruct it jointly across capture periods~\cite{ackermann2025clsplats,zeng2025gaussianupdate,kim2026ltgs,wang2026chronogs}, and chronology methods extend this to photo collections spanning years~\cite{matzen2014chronology,lin2023neusc}. However, each capture in these methods observes a static scene, and the change itself is not observed. Methods that model change within a single monocular video either switch object states at annotated transitions~\cite{liu2023hosnerf} or represent change as continuous motion or as temporal supports of individual primitives~\cite{luiten2024dynamic,fridovich2023kplanes,wu2024fourdgs,yang2024deformable,wang2025shape,lei2025mosca,yang2024realtime4d,li2024spacetime,liao2026sharptimegs}. However, they rely on annotated transitions or do not keep the scene static between changes. In contrast, \ours represents scene changes within a single monocular video that also contains dynamic distractors.

\paragraph{Reconstruction from egocentric video.}
Egocentric reconstruction aims to recover the 3D scene that a wearer records while acting in it, where the hands occlude the scene and the objects they handle are moved. Decomposition methods explain each frame with a time-invariant background and a dynamic component, using a time-coded foreground with a camera-frame actor~\cite{tschernezki2021neuraldiff,tschernezki2025lmf}, deformable foreground Gaussians~\cite{wang2025degauss,chen2026dpdegauss} or a transient filter~\cite{gu2024egolifter}. NeuralDiff and Layered Motion Fusion further represent moved objects in a foreground layer that varies with a per-frame code, and evaluate this layer by segmentation on EPIC Fields~\cite{tschernezki2023epicfields}. However, the background in these methods is time-invariant, which no longer holds once the wearer moves an object. Another line of work follows the moved objects explicitly, reconstructing the evolving scene from clips split at labeled onsets and offsets of interactions~\cite{zhang2025egogaussian} or tracking objects in 3D as poses, tracks and scene graphs~\cite{behrens2025lostfound,plizzari2025outofsight}. However, these methods rely on labels of when interactions occur or track objects without rendering the scene. In contrast, \ours models the background itself as changing over time, within a single decomposition and without labels of when interactions occur.

\section{Method}
\label{sec:method}

\begin{figure*}[t]
\centering
\includegraphics[width=\linewidth]{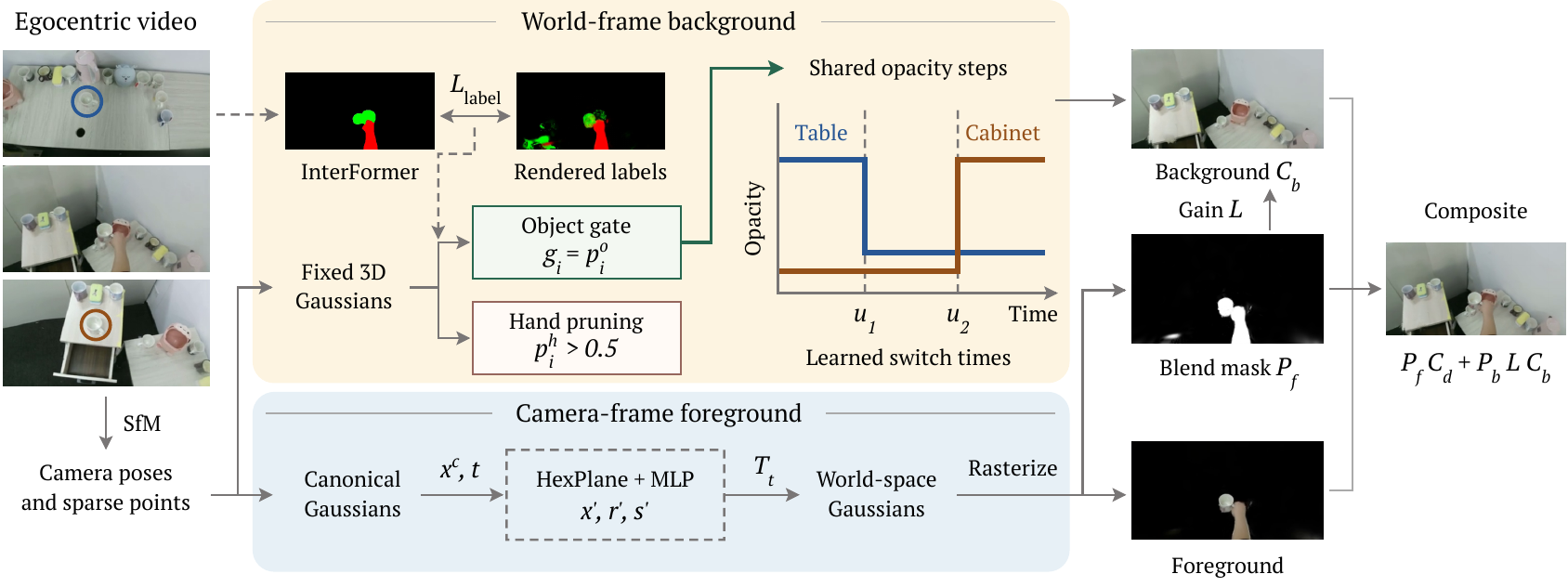}
\caption{\textbf{\ours learns where and when the background changes.}
InterFormer masks supervise per-Gaussian hand (red) and object (green) probabilities in both layers. Only object probability $g_i$ scales opacity increments. Hand probability controls pruning.
We learn shared switch times from image reconstruction. Fixed Gaussians switch off at the cup's old location and on at the new one (schematic).
Camera-frame foreground Gaussians deform before the pose $T_t$ maps them to world coordinates. They provide the blend mask and brightness gain~\cite{wang2025degauss}.
We show supervision on training frame 100 and renders on held-out frame 101 of HOI4D Video4.}
\label{fig:framework}
\end{figure*}

\ours decomposes a monocular egocentric video into a world-frame temporally fine-grained background and a camera-frame deformable foreground, separating persistent scene changes from active hand--object motion.
The inputs are video frames $I_t$, camera-to-world poses $T_t$ and a sparse point cloud from structure-from-motion, together with per-frame hand and contacted-object masks from a 2D hand--object parser~\cite{su2026interformer}.
Time $t$ is normalized to $[0,1]$.
Building on the DeGauss decomposition (\cref{sec:prelim}), we represent each frame with a world-frame background $\G_b$ and a camera-frame deformable foreground $\G_d$ (\cref{fig:framework}).
The background represents persistent scene changes over a piecewise-constant temporal basis (\cref{sec:background}) with adaptive partition boundaries (\cref{sec:switch}).
The camera-frame deformable foreground models the hands and in-hand object motion (\cref{sec:dynamic}), and contact labels constrain the decomposition (\cref{sec:labels}).
We optimize these components with the schedule in \cref{sec:optim}.

\subsection{Preliminaries}
\label{sec:prelim}

We build on DeGauss~\cite{wang2025degauss} to explain each frame through separately rendered background and foreground images.
DeGauss uses world-frame Gaussians for a time-invariant background and a foreground deformed by a HexPlane field~\cite{cao2023hexplane}.
Each Gaussian has a mean $\mu_i$, a covariance $\Sigma_i$ parameterized by rotation and scale, an opacity $\alpha_i$, and a view-dependent color $c_i$ represented by spherical harmonics.
We use Gaussian splatting~\cite{kerbl2023gs} to render each set independently.
For depth-sorted Gaussians, let $G_i$ denote the projected 2D Gaussian evaluated at a pixel.
Its rendered color is
\begin{equation}
C = \sum_i c_i\,\alpha_i\,G_i
    \prod_{j<i}\bigl(1-\alpha_j\,G_j\bigr).
\label{eq:blend}
\end{equation}

The composition masks combine the two renders, while a brightness gain accounts for illumination variation in the background.
Each foreground Gaussian carries three additional scalars, rasterized with \cref{eq:blend} into maps $M_f$, $M_b$ and $B$.
The composition masks are $P_f=M_f/(M_f+M_b)$ and $P_b=1-P_f$.
The background brightness gain is $L=0.5+\phi(B)$, where $\phi$ is the piecewise-linear mapping of DeGauss.
Writing the background and foreground renders as $C_b$ and $C_f$, respectively, the composite is
\begin{equation}
\hat C_t = P_f\,C_f + P_b\,\bigl(L\odot C_b\bigr),
\label{eq:compose}
\end{equation}
where $\odot$ denotes elementwise multiplication.

\subsection{Temporally fine-grained background}
\label{sec:background}

We propose a temporally fine-grained background to represent discrete static states while keeping the scene static within each state.
Our observation is that object rearrangement produces distinct static states separated by interaction intervals.
We represent these states with different groups of Gaussians, whose means, covariances and color parameters are learned but time-independent.
Only their opacity varies with time, activating or deactivating fixed 3D primitives across states.

To enforce piecewise constancy, we parameterize background opacity over a low-degree-of-freedom basis of $K$ unit step functions $s_k(t)=[t>u_k]$ with partition boundaries $u_k\in[0,1]$.
Let $o_i$ denote the base opacity logit of background Gaussian $i$, $\Delta_{ik}$ its learned increment for basis step $k$, and $g_i\in[0,1]$ the object contact gate defined in \cref{sec:labels}.
With the sigmoid function $\sigma$, its opacity is
\begin{equation}
\alpha_i(t)
=
\sigma\Bigl(o_i+g_i\sum_{k=1}^{K}\Delta_{ik}s_k(t)\Bigr).
\label{eq:opacity}
\end{equation}

Sharing the partition boundaries $\{u_k\}_{k=1}^{K}$ across all background Gaussians divides the video into at most $K+1$ intervals in which the entire background is strictly static.
The increments $\Delta_{ik}$ remain Gaussian-specific, allowing Gaussians at a vacated location to turn off and Gaussians at a newly occupied location to turn on across different intervals.
While an object is being carried by the hand, the deformable foreground explains the moving object ($P_f\approx 1$), so any boundary $u_k$ falling between the pre-interaction and post-interaction static intervals suffices to separate the two static states without requiring $u_k$ to coincide with the exact frame of hand contact.
All frames within a static interval jointly constrain the same static state, preserving multi-view geometric consistency.

\subsection{Adaptive partition boundaries}
\label{sec:switch}

We initialize the $K$ partition boundaries uniformly across $[0,1)$ and adapt them with image reconstruction losses while retaining hard steps in the rendered background.
Because the hard step $s_k(t)=[t>u_k]$ has zero derivative with respect to $u_k$ almost everywhere, we keep the hard step in the forward pass and, following the idea of Neural Scene Chronology~\cite{lin2023neusc}, take surrogate gradients for $u_k$ and a scale parameter $\beta_k$ from a smooth Laplace cumulative distribution function.
Using the effective width $\tilde\beta_k=\max(|\beta_k|,10^{-3})$, the backward approximation is
\begin{equation}
\bar s_k(t)=
\begin{cases}
\frac{1}{2}\exp\!\bigl((t-u_k)/\tilde\beta_k\bigr),
    & t\leq u_k,\\
1-\frac{1}{2}\exp\!\bigl(-(t-u_k)/\tilde\beta_k\bigr),
    & t>u_k.
\end{cases}
\label{eq:step}
\end{equation}

The scale $\beta_k$ governs only the temporal window of the backward gradient, while the forward pass remains piecewise constant.
Because each $u_k$ is shared, its gradient aggregates photometric residuals from all gated background Gaussians, shifting interval boundaries to accommodate static intervals where static states are observed.

\subsection{Camera-frame deformable foreground}
\label{sec:dynamic}

We replace the world-frame foreground of DeGauss with a camera-frame deformable foreground $\G_d$ to model the hands and object motion between pick-up and put-down.
The camera frame follows the wearer, as in the actor stream of NeuralDiff~\cite{tschernezki2021neuraldiff}; a HexPlane field~\cite{cao2023hexplane} deforms the Gaussians over camera-frame position and time before $T_t$ maps them into world coordinates.
These Gaussians use view-independent colors, retain the composition-mask and brightness scalars of DeGauss, and produce a render $C_d$ that replaces $C_f$ in \cref{eq:compose}.

\subsection{Contact labels}
\label{sec:labels}

We use contact labels to guide the temporal variation of background Gaussians.
Image reconstruction alone can explain foreground motion either through the deformable foreground or through background opacity changes.
With ungated opacity increments, Gaussians in static regions of the background could also switch to explain transient foreground motion, disturbing the reconstruction of these regions.
Hand--object interactions provide a spatial cue for persistent scene changes, motivating object-dependent opacity changes and the exclusion of hands from the background.

\paragraph{Labels.}
We lift the parser masks into per-Gaussian probabilities that provide the object and hand labels for these constraints.
The parser supplies a hand mask $M^h_t$ and a contacted-object mask $M^o_t$ for each training frame.
Every Gaussian in $\G_b$ and $\G_d$ carries two logits whose sigmoids give its hand and object probabilities $p^h_i$ and $p^o_i$.
Following Semantic-NeRF~\cite{zhi2021semanticnerf}, we render these probabilities as color channels using \cref{eq:blend}, obtaining background and foreground label images $\Lambda_b$ and $\Lambda_d$.
Let $\operatorname{sg}$ denote stop-gradient.
We supervise their composition with a squared error averaged over pixels,
\begin{equation}
\mathcal{L}_{\mathrm{label}}
=
\bigl\|\operatorname{sg}(P_f)\,\Lambda_d+\operatorname{sg}(P_b)\,\Lambda_b-[M^h_t,M^o_t]\bigr\|_2^2.
\label{eq:label}
\end{equation}
We also detach geometry, opacity and masks in the label renders, so this loss updates only the label logits.
Each label thus aggregates parser evidence across the pixels and frames covered by its Gaussian.

\paragraph{Object contact gate.}
We use the object probability as an object contact gate on each background Gaussian's opacity increments, setting $g_i=\operatorname{sg}(p^o_i)$ in \cref{eq:opacity}.
Small object probabilities reduce the scale of temporal opacity changes, as for Gaussians on walls or counters that rarely overlap contacted-object masks.
The gate remains soft, so nonzero probabilities permit changes through the learned increments.
Stopping the gradient prevents image losses from increasing $p^o_i$ simply to enlarge this scale.

\paragraph{Hand exclusion.}
We exclude hands from the background by removing background Gaussians classified as hands ($p^h_i>0.5$) at every densification step of the fine stage.

\subsection{Training}
\label{sec:optim}

\paragraph{Objective.}
We optimize the image decomposition with the DeGauss losses and add label supervision in the fine stage.
With $\G_d$ serving as the foreground, the DeGauss objective supervises $\hat C_t$ against $I_t$ using L1 and D-SSIM losses, supervises each component where its composition mask is confident, and retains the original regularization terms, including those on masks and Gaussian scales.
In the fine stage, we additionally apply the DeGauss scale penalty to the deformed scales of $\G_d$ and add $\mathcal{L}_{\mathrm{label}}$ from \cref{eq:label}.

\paragraph{Schedule.}
We first estimate the decomposition with base opacities, then optimize its temporal variation using the coarse-to-fine schedule of DeGauss.
The coarse stage renders the background with $\sigma(o_i)$ and omits the label loss.
Only the fine stage activates the opacity steps, label supervision and hand exclusion.
We retain the densification, pruning and opacity-reset schedule of DeGauss.

\paragraph{Initialization and densification.}
We initialize the two components from the spatial extent of the structure-from-motion points and start with no temporal opacity increments.
The points initialize $\G_b$, while $\G_d$ is initialized randomly inside their camera-frame bounding box.
The increments $\Delta_{ik}$ and the hand and object logits start at zero.
Gaussians created by densification inherit these increments and logits from their parent.
Partition-boundary initialization and optimization hyperparameters are specified in \cref{sec:setup}.

\paragraph{Opacity reset.}
We adapt the partial opacity reset of DeGauss to suppress floaters while retaining the learned temporal increments.
DeGauss resets a random 70\% of background Gaussians to $\min(\alpha_i,0.01)$.
For each selected Gaussian with time-dependent opacity, we shift the entire logit profile by one constant so that its maximum opacity over the clip becomes $\min(\max_t\alpha_i(t),0.01)$.
This changes the base logit $o_i$ while keeping every increment $\Delta_{ik}$.

\section{Experiments}
\label{sec:exp}

\begin{table*}[t]
\centering
\footnotesize
\setlength{\tabcolsep}{2.1pt}
\begin{tabular}{l ccc ccc c ccc ccc c}
\toprule
 & \multicolumn{7}{c}{HOI4D} & \multicolumn{7}{c}{EPIC-KITCHENS} \\
\cmidrule(lr){2-8}\cmidrule(lr){9-15}
 & \multicolumn{3}{c}{Semi-Static (SS)} & \multicolumn{3}{c}{Static Region} & Fused & \multicolumn{3}{c}{Semi-Static (SS)} & \multicolumn{3}{c}{Static Region} & Fused \\
\cmidrule(lr){2-4}\cmidrule(lr){5-7}\cmidrule(lr){8-8}\cmidrule(lr){9-11}\cmidrule(lr){12-14}\cmidrule(lr){15-15}
Method & PSNR$\uparrow$ & SSIM$\uparrow$ & LPIPS$\downarrow$ & PSNR$\uparrow$ & SSIM$\uparrow$ & LPIPS$\downarrow$ & PSNR$\uparrow$ & PSNR$\uparrow$ & SSIM$\uparrow$ & LPIPS$\downarrow$ & PSNR$\uparrow$ & SSIM$\uparrow$ & LPIPS$\downarrow$ & PSNR$\uparrow$ \\
\midrule
3DGS~\cite{kerbl2023gs} & \cellcolor{orange!35}26.12 & \cellcolor{orange!35}0.840 & \cellcolor{orange!35}0.130 & 32.27 & 0.964 & 0.102 & \cellcolor{yellow!45}28.70 & \cellcolor{yellow!45}34.15 & \cellcolor{orange!35}0.949 & \cellcolor{orange!35}0.071 & \cellcolor{orange!35}35.83 & \cellcolor{orange!35}0.969 & \cellcolor{yellow!45}0.102 & \cellcolor{yellow!45}33.59 \\
SpotLessSplats~\cite{sabour2024spotless} & 12.52 & 0.254 & 0.602 & 31.27 & 0.962 & 0.112 & 24.07 & 26.54 & 0.796 & 0.187 & 32.15 & 0.951 & 0.138 & 27.58 \\
WildGaussians~\cite{kulhanek2024wildgaussians} & \cellcolor{yellow!45}24.11 & \cellcolor{yellow!45}0.791 & \cellcolor{yellow!45}0.191 & \cellcolor{yellow!45}32.95 & \cellcolor{yellow!45}0.973 & \cellcolor{yellow!45}0.084 & 27.87 & 31.78 & 0.912 & \cellcolor{yellow!45}0.113 & 34.91 & 0.965 & 0.113 & 31.67 \\
NeuralDiff~\cite{tschernezki2021neuraldiff} & 13.21 & 0.303 & 0.577 & 18.28 & 0.742 & 0.423 & 18.40 & 25.07 & 0.781 & 0.223 & 26.41 & 0.877 & 0.259 & 26.66 \\
DeGauss~\cite{wang2025degauss} & 23.45 & 0.642 & 0.280 & \cellcolor{orange!35}35.04 & \cellcolor{orange!35}0.977 & \cellcolor{orange!35}0.070 & \cellcolor{orange!35}34.01 & \cellcolor{orange!35}35.35 & \cellcolor{yellow!45}0.946 & \cellcolor{orange!35}0.071 & \cellcolor{yellow!45}35.64 & \cellcolor{yellow!45}0.968 & \cellcolor{orange!35}0.095 & \cellcolor{orange!35}35.38 \\
\ours & \cellcolor{red!30}31.19 & \cellcolor{red!30}0.895 & \cellcolor{red!30}0.085 & \cellcolor{red!30}36.19 & \cellcolor{red!30}0.981 & \cellcolor{red!30}0.064 & \cellcolor{red!30}35.28 & \cellcolor{red!30}35.92 & \cellcolor{red!30}0.960 & \cellcolor{red!30}0.066 & \cellcolor{red!30}36.98 & \cellcolor{red!30}0.974 & \cellcolor{red!30}0.091 & \cellcolor{red!30}36.44 \\
\bottomrule
\end{tabular}

\caption{\textbf{Regional background and held-out frame reconstruction.} Mean metrics across HOI4D (left) and EPIC-KITCHENS (right). For \ours, DeGauss and NeuralDiff, \emph{Semi-Static (SS)} and \emph{Static Region} evaluate the rendered background on manipulated objects in static intervals and remaining non-dynamic pixels, while \emph{Fused} evaluates the fused image. 3DGS, SpotLessSplats and WildGaussians lack a separate dynamic layer and are evaluated on full renders across all columns (\cref{sec:setup}). Red, orange and yellow mark the top three values.}
\label{tab:main}\vspace{-6pt}
\end{table*}

We evaluate whether \ours reconstructs temporally fine-grained backgrounds on held-out frames and across the static states of rearranged objects, comparing it with static, distractor-free and static--dynamic decomposition baselines.

\subsection{Experimental setup}
\label{sec:setup}

\paragraph{Datasets.}
We use the nine clips released with EgoGaussian~\cite{zhang2025egogaussian}. Five come from HOI4D~\cite{liu2022hoi4d}, each with 300 frames in which a hand picks up an object and puts it down twice. Four come from EPIC-KITCHENS~\cite{damen2018epic,damen2022rescaling}, with 296 to 1398 frames and one such interaction. Frames range from $399\times 228$ to $482\times 269$ pixels. The hand and object masks released with the clips serve for evaluation and for excluding hand and object pixels from feature extraction in structure-from-motion. Because the camera poses released with EgoGaussian are inaccurate, we re-estimate the camera poses and initial point cloud of every clip with GLOMAP~\cite{pan2024glomap} run on all frames of the clip, with frames of few observations re-registered to the map.

\begin{table}[t]
\centering
\footnotesize
\setlength{\tabcolsep}{3.2pt}
\begin{tabular}{l cc cc cc}
\toprule
 & \multicolumn{2}{c}{HOI4D} & \multicolumn{2}{c}{EPIC-KITCHENS} & \multicolumn{2}{c}{All} \\
\cmidrule(lr){2-3}\cmidrule(lr){4-5}\cmidrule(lr){6-7}
Method & mAP$\uparrow$ & $\text{AP}_{\text{stat}}\uparrow$ & mAP$\uparrow$ & $\text{AP}_{\text{stat}}\uparrow$ & mAP$\uparrow$ & $\text{AP}_{\text{stat}}\uparrow$ \\
\midrule
DeGauss & 79.8 & 66.4 & 74.0 & 49.5 & 77.2 & 58.9 \\
\ours & \textbf{85.5} & \textbf{77.6} & \textbf{76.7} & \textbf{74.8} & \textbf{81.6} & \textbf{76.4} \\
\bottomrule
\end{tabular}

\caption{\textbf{Dynamic--static decomposition.} Foreground average precision (\%) against active foreground on all test frames ($\text{mAP}$) and pooled over static-interval frames ($\text{AP}_{\text{stat}}$).}
\label{tab:decomp}\vspace{-12pt}
\end{table}

\newlength{\qualw}\setlength{\qualw}{0.150\textwidth}
\newlength{\qualh}\setlength{\qualh}{0.5625\qualw}
\newcommand{\qualimg}[1]{\includegraphics[width=\qualw]{fig/img/qual_#1.png}}
\newcommand{\qualscene}[1]{\smash{\raisebox{-1.0\qualh}{\rotatebox{90}{\makebox[\qualh]{\scriptsize\textbf{#1}}}}}}
\newcommand{\qualrow}[1]{\rotatebox{90}{\makebox[\qualh]{\scriptsize\textbf{#1}}}}
\newcommand{\qualhead}[1]{\scriptsize\textbf{#1}}
\begin{figure*}[t]
\centering
\setlength{\tabcolsep}{0.5pt}
\renewcommand{\arraystretch}{0.5}
\begin{tabular}{cc cccccc}
& & \qualhead{Input} & \qualhead{SpotLessSplats} & \qualhead{WildGaussians} & \qualhead{NeuralDiff} & \qualhead{DeGauss} & \qualhead{\ours} \\[1pt]
\input{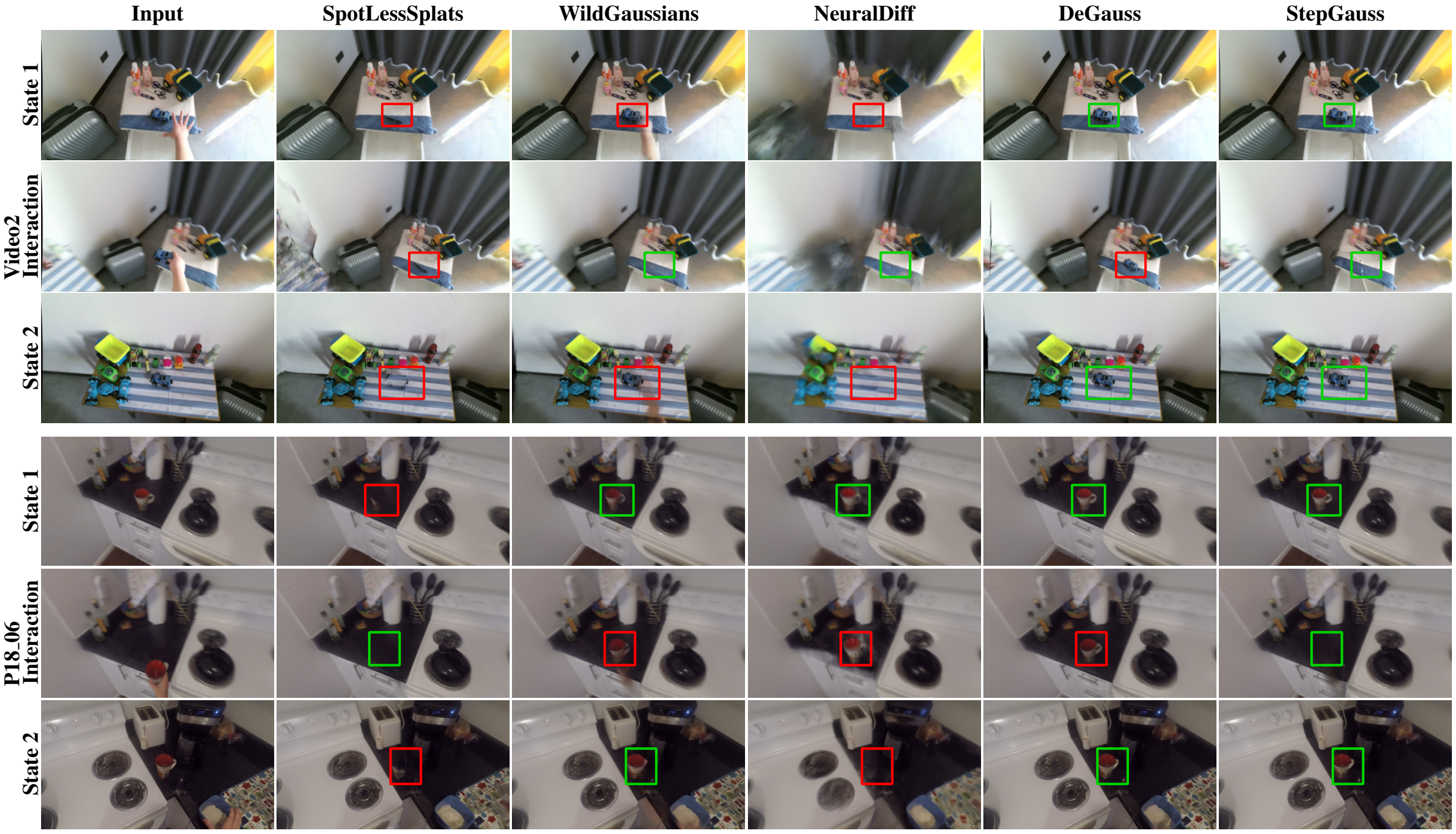}
\end{tabular}
\caption{\textbf{Temporally fine-grained background reconstruction across interactions.} Held-out frames of HOI4D Video2 and EPIC-KITCHENS P18\_06 before (\emph{State 1}), during (\emph{Interaction}) and after (\emph{State 2}) rearrangement. In Video2 (frames 117, 211, 291), a car is moved from the cloth onto the striped table. In P18\_06 (frames 16853, 16955, 17151), a mug is moved from the left counter to the counter beside the coffee maker. SpotLessSplats and WildGaussians show full renders, and the other methods show their backgrounds. Boxes mark the resting or vacated location of the moved object, red where the tile shows a missing, translucent or ghosted object or a hand remnant, and green otherwise.}
\label{fig:qual}\vspace{-12pt}
\end{figure*}

\newcommand{\maskimg}[1]{\includegraphics[width=0.112\linewidth]{fig/img/mask_#1.png}}
\newcommand{\maskrow}[1]{\rotatebox{90}{\makebox[0.064\linewidth]{\scriptsize\textbf{#1}}}}
\newcommand{\maskhead}[2]{\scriptsize\shortstack{\textbf{#1}\\\textbf{#2}}}
\begin{figure*}[!t]
\centering
\setlength{\tabcolsep}{0.4pt}
\renewcommand{\arraystretch}{0.5}
\begin{tabular}{ccccccccc}
& \maskhead{Input}{Image} & \maskhead{Annotated}{Foreground} & \maskhead{DeGauss}{Composite} & \maskhead{DeGauss}{Background} & \maskhead{DeGauss}{Foreground} & \maskhead{\ours}{Composite} & \maskhead{\ours}{Background} & \maskhead{\ours}{Foreground} \\[1pt]
\input{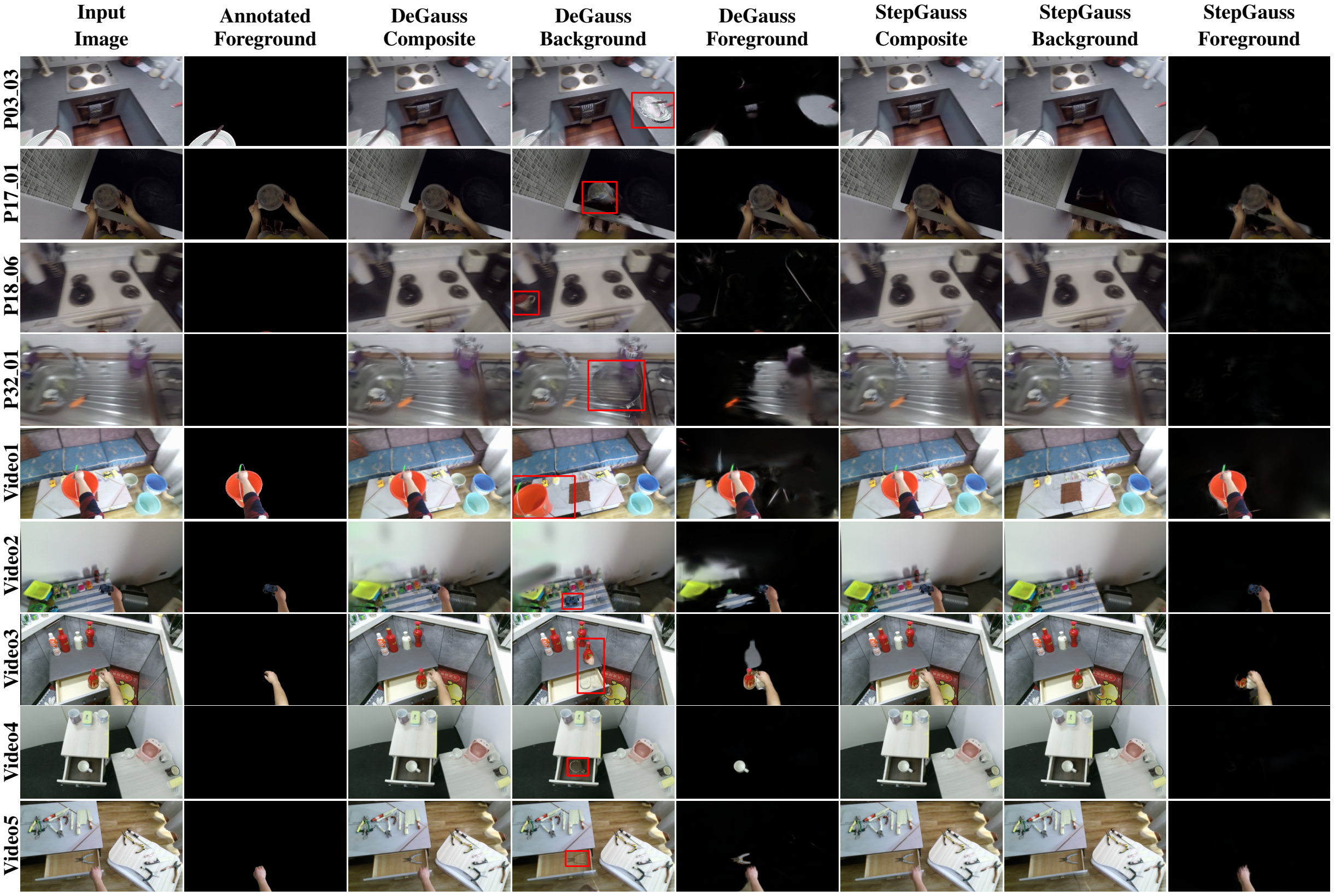}
\end{tabular}
\caption{\textbf{Composite renders, backgrounds and foregrounds on held-out frames.} The annotated foreground contains the hands and, during interaction, the manipulated object. A method's foreground is its foreground render weighted by $P_f$. In EPIC-KITCHENS and HOI4D Video1 to Video3, the DeGauss background renders ghosts of moved objects that its foreground covers in the composite. In HOI4D Video3 to Video5, the DeGauss foreground models semi-static objects and its background renders them translucent. Red boxes mark these regions on the DeGauss background.}
\label{fig:masks}\vspace{-14pt}
\end{figure*}

\paragraph{Protocol and metrics.}
We train on even frames and test on odd frames. Full-frame metrics alone allow the dynamic layer to paint over background errors, while a single metric over all non-dynamic pixels is dominated by large unmoved surfaces and masks errors on small rearranged objects. Following EPIC Fields~\cite{tschernezki2023epicfields}, which separates scene elements by their motion regime for targeted evaluation, we split non-dynamic test pixels into the \emph{Semi-Static (SS)} region and the \emph{Static} region (\cref{tab:main}). The \emph{SS} region covers objects that move during the video while they are in static intervals (excluding hands), testing whether the background reconstructs each static state rather than erasing rearranged objects as distractors or absorbing them into the foreground. The \emph{Static} region covers the remaining non-dynamic pixels, including footprints vacated by moved objects, measuring both unoccluded environment fidelity and whether ghosts left at previous object locations are removed from the background. For \ours, DeGauss and NeuralDiff, we evaluate rendered backgrounds on SS and Static (scaled by the brightness gain for \ours and DeGauss), and evaluate \emph{Fused} PSNR on the fused image (composite \cref{eq:compose} inside hand and object masks, background outside). Static and distractor-free baselines without a dynamic component (3DGS, SpotLessSplats, WildGaussians) are evaluated on full renders across all three columns. We report PSNR, SSIM~\cite{wang2004ssim} and VGG LPIPS~\cite{zhang2018lpips}. Following NeuralDiff~\cite{tschernezki2021neuraldiff}, we also evaluate $P_f$ against active foreground (hands in all frames, plus manipulated objects during interactions) via per-frame $\text{mAP}$ and static-interval pooled $\text{AP}_{\text{stat}}$ (\cref{tab:decomp}).

\paragraph{Baselines and implementation details.}
We compare \ours with 3DGS~\cite{kerbl2023gs} (30k iterations), SpotLessSplats~\cite{sabour2024spotless} (30k iterations), WildGaussians~\cite{kulhanek2024wildgaussians} (30k iterations, \texttt{nerfonthego} setting without sky or world-size pruning), NeuralDiff~\cite{tschernezki2021neuraldiff} (10 epochs) and DeGauss~\cite{wang2025degauss} under identical poses, initial point clouds and frame splits. We run DeGauss with the same schedule as \ours (halving the iterations of its Aria setting) and prune foreground Gaussians whose deformed scale exceeds the deformation grid diagonal to avoid floating-point overflow during training. Both \ours and DeGauss train for 1{,}000 coarse and 60{,}000 fine iterations, densify until iteration 48{,}000, reset opacities every 2{,}000 iterations and prune Gaussians with opacity below 0.015. \ours uses $K=16$ steps with boundaries $u_k$ initialized at the centers of $K$ equal intervals of $[0,1)$ and scales $\beta_k = 0.3$, optimized with Adam at learning rate $5\times 10^{-4}$. Increments $\Delta_{ik}$ and labels use the base opacity learning rate. Training masks come from InterFormer~\cite{su2026interformer} trained on EgoHOS~\cite{zhang2022egohos}, whose two hand classes form $M^h_t$ and three contacted-object classes form $M^o_t$.

\subsection{Results}
\label{sec:results}

\paragraph{Held-out scene reconstruction.}
In \cref{tab:main}, \ours achieves the highest Fused PSNR on HOI4D (35.28 vs.\ 34.01\,dB for DeGauss) and EPIC-KITCHENS (36.44 vs.\ 35.38\,dB), averaging 35.80\,dB across all nine clips (+1.18\,dB over DeGauss's 34.62\,dB). Static and distractor-free baselines without a dynamic foreground incur large errors on hands and moving objects (30.87\,dB for 3DGS, 29.56\,dB for WildGaussians and 25.63\,dB for SpotLessSplats overall).

\paragraph{Temporally fine-grained background reconstruction.}
In \cref{tab:main}, \ours leads every metric in both SS and Static regions. On SS, it improves over DeGauss from 23.45 to 31.19\,dB (+7.74\,dB; SSIM 0.642 to 0.895) on HOI4D and from 35.35 to 35.92\,dB (SSIM 0.946 to 0.960) on EPIC-KITCHENS. SpotLessSplats drops to 12.52\,dB SS PSNR on HOI4D by removing semi-static objects, while 3DGS and WildGaussians blur across static states (26.12 and 24.11\,dB on HOI4D). On Static, \ours improves over DeGauss from 35.04 to 36.19\,dB on HOI4D and from 35.64 to 36.98\,dB on EPIC-KITCHENS. \cref{fig:qual} visualizes backgrounds across \emph{State 1}, \emph{Interaction} and \emph{State 2} on HOI4D Video2 and EPIC-KITCHENS P18\_06. SpotLessSplats removes the car and the mug in both static states. NeuralDiff blurs under egocentric motion and omits the car in both static states and the mug in State 2. WildGaussians leaves hand remnants on the car and a translucent mug at its vacated location. DeGauss reconstructs both objects in the static states but retains a ghost of each after it is picked up, the car on the cloth in Video2 and a solid mug on the counter in P18\_06, and NeuralDiff retains the same ghost of the mug. \ours reconstructs each static state and leaves the vacated location empty during the interaction. \cref{fig:teaser} similarly shows HOI4D Video5 from a held-out view across three static intervals.

\paragraph{Dynamic--static decomposition.}
In \cref{tab:decomp}, \ours raises active foreground mAP from 77.2\% to 81.6\% (79.8\% to 85.5\% on HOI4D; 74.0\% to 76.7\% on EPIC-KITCHENS) and static-interval pooled AP ($\text{AP}_{\text{stat}}$) from 58.9\% to 76.4\% (+17.5 points; 49.5\% to 74.8\% on EPIC-KITCHENS). \cref{fig:masks} shows why a time-invariant background degrades the decomposition. In EPIC-KITCHENS and in HOI4D Video1 to Video3, DeGauss activates its foreground during static intervals to cover ghosts retained at vacated locations. In HOI4D Video3 to Video5, its foreground absorbs semi-static objects even during static intervals, leaving them missing or translucent in the background. By switching between static states, \ours confines its foreground to hands and moving objects while keeping semi-static objects in the background during static intervals.

\begin{table}[t]
\centering
\footnotesize
\setlength{\tabcolsep}{2.2pt}
\begin{tabular}{l ccc c}
\toprule
 & \multicolumn{3}{c}{Semi-Static (SS)} & Fused \\
\cmidrule(lr){2-4}\cmidrule(lr){5-5}
Variant & PSNR$\uparrow$ & SSIM$\uparrow$ & LPIPS$\downarrow$ & PSNR$\uparrow$ \\
\midrule
w/o opacity steps & 29.84 & 0.835 & 0.136 & \cellcolor{yellow!45}35.98 \\
w/o object contact gate & 33.89 & 0.921 & 0.088 & 34.72 \\
w/o hand exclusion & \cellcolor{orange!35}35.63 & \cellcolor{orange!35}0.964 & \cellcolor{orange!35}0.052 & \cellcolor{red!30}36.69 \\
World-frame deformable foreground & \cellcolor{yellow!45}35.00 & \cellcolor{yellow!45}0.954 & \cellcolor{yellow!45}0.054 & 35.29 \\
\midrule
\ours (Full) & \cellcolor{red!30}36.00 & \cellcolor{red!30}0.970 & \cellcolor{red!30}0.048 & \cellcolor{orange!35}36.03 \\
\bottomrule
\end{tabular}

\caption{\textbf{Ablation study.} Average Semi-Static (SS) background metrics and Fused PSNR on four sampled clips (Video2, Video4, Video5, P32\_01). Red, orange and yellow mark the top three.}
\label{tab:ablation}\vspace{-15pt}
\end{table}

\paragraph{Ablation study.}
\cref{tab:ablation} ablates each component on four clips (HOI4D Video2, Video4, Video5 and EPIC-KITCHENS P32\_01). Removing opacity steps (\emph{w/o opacity steps}) keeps the background time-invariant, dropping SS PSNR by 6.16\,dB (36.00 to 29.84\,dB), SSIM from 0.970 to 0.835 and LPIPS from 0.048 to 0.136, while Fused PSNR changes by 0.05\,dB (35.98 vs.\ 36.03\,dB) as the composite masks missing objects. Removing the object contact gate (\emph{w/o object contact gate}, $g_i=1$) lets background Gaussians on static surfaces fit transient changes, lowering SS PSNR by 2.11\,dB (33.89\,dB; SSIM 0.921, LPIPS 0.088) and Fused PSNR by 1.31\,dB (34.72\,dB). Using a world-frame foreground (\emph{World-frame deformable foreground}) lowers SS PSNR by 1.00\,dB (35.00\,dB; SSIM 0.954, LPIPS 0.054) and Fused PSNR by 0.74\,dB (35.29\,dB). Removing hand exclusion (\emph{w/o hand exclusion}) increases Fused PSNR to 36.69\,dB (+0.66\,dB) by retaining background Gaussians behind hands, at a cost to SS quality (35.63\,dB, 0.964 SSIM, 0.052 LPIPS); we retain hand exclusion to prioritize manipulated-object quality.

\section{Conclusion}
\label{sec:conclusion}

\ours decomposes a monocular egocentric video into a camera-frame deformable foreground and temporally fine-grained 3D backgrounds. By parameterizing background opacity over a contact-guided piecewise-constant temporal basis with shared partition boundaries and pairing it with a camera-frame deformable foreground, \ours captures the static states of rearranged objects while keeping the background static within each static interval. On nine clips from HOI4D and EPIC-KITCHENS, \ours improves held-out reconstruction, semi-static background accuracy and dynamic--static decomposition AP over DeGauss, removing the ghosts of moved objects (\cref{fig:qual}).

\paragraph{Limitations.}
Under sparse monocular viewpoints during hand--object interactions, unconstrained Gaussians can form floaters. Around a persistent scene change, the background can retain a translucent remnant of the previous state or show part of the next state early. Future work could regularize geometry with monocular depth priors.

\clearpage
\section*{LLM Usage Statement}
Claude Code and OpenAI Codex were used as assistive tools in preparing this work across three areas: (1)~\emph{text}: language polishing, wording refinement, and grammar checking across the full manuscript; (2)~\emph{figures}: scripting and layout assistance for figure generation and visualization; and (3)~\emph{code and experiments}: coding assistance for data-processing and quantitative analysis scripts in part of the experimental evaluation. All core research ideas, method designs, model training, experimental results, and citations were conceived, executed, and verified by the authors, who take full responsibility for the accuracy and originality of all content in this paper.

{
    \small
    \bibliographystyle{ieeenat_fullname}
    \bibliography{main}
}

\clearpage
\setcounter{section}{0}
\setcounter{figure}{0}
\setcounter{table}{0}
\setcounter{equation}{0}
\renewcommand{\thesection}{\Alph{section}}
\renewcommand{\thefigure}{S\arabic{figure}}
\renewcommand{\thetable}{S\arabic{table}}
\renewcommand{\theequation}{S\arabic{equation}}
\renewcommand{\theHsection}{supp.\arabic{section}}
\renewcommand{\theHfigure}{supp.\arabic{figure}}
\renewcommand{\theHtable}{supp.\arabic{table}}
\renewcommand{\theHequation}{supp.\arabic{equation}}
\maketitlesupplementary
\graphicspath{{supp/fig/}}
\newcommand{\suppfig}[2][]{\includegraphics[#1]{#2}}

\section{Evaluation Protocol, Baseline Settings, and Per-Clip Breakdown}
\label{sec:supp_detailed}

\paragraph{Benchmark scale and protocol provenance.}
Our benchmark uses all nine egocentric human--object interaction sequences released by EgoGaussian~\cite{zhang2025egogaussian} ($5$ HOI4D~\cite{liu2022hoi4d} and $4$ EPIC-KITCHENS~\cite{damen2018epic,damen2022rescaling} clips, $296$--$1{,}398$ frames per clip), directly following EgoGaussian's clip selection, image resolution ($1/4$ downsampled to $399\times 228$--$482\times 269$), per-frame hand and object masks, and interleaved (even/odd) train/test split (complemented by our contiguous-block hold-out split in \cref{sec:supp_block_holdout}). Note that evaluating per-scene optimization methods on $4$--$10$ sequences is standard in egocentric 3D reconstruction and scene decomposition, such as DeGauss~\cite{wang2025degauss} ($4$ egocentric sequences, plus $6$ NeRF-on-the-Go and $6$ Neu3D scenes), EgoGaussian~\cite{zhang2025egogaussian} ($8$ paper and $9$ released clips), DP-DeGauss~\cite{chen2026dpdegauss} ($9$ clips across HOI4D, EPIC, and Hot3D), and NeuralDiff~\cite{tschernezki2021neuraldiff} ($10$ EPIC-Diff sequences).

\paragraph{Shared GLOMAP calibration.}
Following standard practice in monocular and distractor-free novel-view synthesis benchmarks~\cite{kerbl2023gs,sabour2024spotless,kulhanek2024wildgaussians,wang2025degauss,zhang2025egogaussian}, we run offline Structure-from-Motion (GLOMAP~\cite{pan2024glomap}) once per sequence to establish a shared world coordinate frame, registered test camera poses, and a common initial sparse point cloud for all compared methods, while excluding held-out test frames from all Gaussian splatting optimization stages. Hand and manipulated-object masks are used to exclude dynamic pixels from SIFT extraction, and frames with fewer observations than one quarter of the clip median are re-registered to the map via PnP. We replace the camera poses released with EgoGaussian~\cite{zhang2025egogaussian} because its EPIC-KITCHENS poses are taken from EPIC Fields~\cite{tschernezki2023epicfields}, which runs bundle adjustment only on sparse keyframes and registers the remaining $90\%$--$96\%$ of frames via PnP alone ($1.52$--$1.90$\,px mean reprojection error across the four clips, reduced to $0.40$--$0.68$\,px by GLOMAP), and its released HOI4D Video4 calibration exhibits large focal-length and trajectory errors relative to the official HOI4D camera trajectory ($20.65$\,cm median position error and $7.50^\circ$ median orientation error, reduced to $5.38$\,cm and $5.58^\circ$ by GLOMAP, alongside correcting Video4's annotated interaction intervals to frames $60$--$160$ and $200$--$250$). Under EgoGaussian's own hand-zeroed full-image evaluation, switching to our GLOMAP poses has no negative effect on EgoGaussian, raising its Static/Dynamic PSNR over its paper-reported numbers~\cite{zhang2025egogaussian} from $30.99/30.33$ to $32.30/32.24$\,dB on HOI4D and from $28.33/28.34$ to $32.72/34.82$\,dB on EPIC-KITCHENS ($33.05$\,dB nine-clip overall, vs.\ $39.21$\,dB for \ours). All EgoGaussian results reported in this work are computed from runs on these registered GLOMAP poses.

\paragraph{Semi-Static object evaluation protocol.}
We adopt the definition of \emph{Semi-Static (SS)} objects from EPIC Fields~\cite{tschernezki2023epicfields}: objects that move at some point during the video but are stationary at the current frame. Whereas EPIC Fields uses this category for 2D unsupervised dynamic object segmentation (treating semi-static objects as foreground targets for time-invariant 3D models) and evaluates novel-view synthesis PSNR only on full frames or coarse active-foreground/background masks, we evaluate background rendering quality ($L_t \odot C_b(t)$) directly inside the \emph{Semi-Static (SS)} region (manipulated objects during static intervals, excluding hands) and the complementary \emph{Static} region (remaining non-dynamic pixels, including footprints vacated by moved objects). This tests whether the background model reconstructs relocated objects in each stationary state rather than letting errors on small manipulated objects be diluted by large unmoved background surfaces or covered up by the foreground layer. Correspondingly, in dynamic--static decomposition (Tab.~2 of the main paper), only active foreground (hands in all frames plus objects during interaction intervals) is positive foreground, while semi-static objects during static intervals belong to the background.

\begin{table}[t]
\centering
\scriptsize
\setlength{\tabcolsep}{3.5pt}
\resizebox{\columnwidth}{!}{%
\begin{tabular}{l cc}
\toprule
Clip & DeGauss (no scale pruning) & DeGauss (with scale pruning) \\
\midrule
HOI4D Video1 & 34.28 & 34.13 \\
HOI4D Video2 & 30.85 & 30.98 \\
HOI4D Video3 & 30.06 & 29.24 \\
HOI4D Video4 & \texttt{NaN} & 38.38 \\
HOI4D Video5 & 37.34 & 37.29 \\
\midrule
EK P03\_03 & \texttt{NaN} & 34.85 \\
EK P17\_01 & 30.47 & 30.39 \\
EK P18\_06 & 42.75 & 42.73 \\
EK P32\_01 & 33.38 & 33.54 \\
\bottomrule
\end{tabular}%
}
\caption{\textbf{Fused PSNR (dB) of DeGauss~\cite{wang2025degauss} with and without foreground deformed-scale pruning.} \texttt{NaN} indicates that training aborted due to \texttt{NaN} loss.}
\label{tab:supp_degauss_noprune}
\end{table}

\paragraph{Baseline settings.}
\begin{itemize}
\item \textbf{EgoGaussian~\cite{zhang2025egogaussian}.} EgoGaussian uses annotated interaction onset and offset timestamps to split each video into static and dynamic segments, fits a static 3DGS model on the static segments with hands masked out, segments the manipulated object, and tracks a single 6-DoF rigid object pose across dynamic frames. We run the official implementation across all nine clips under our shared GLOMAP poses, initial point clouds, and even/odd train/test frame split. Because EgoGaussian renders only the static background and the posed rigid object without modeling the wearer's hands, we evaluate its full render on the SS and Static regions (both of which exclude hands) and, in the Fused column of \cref{tab:supp_tab1_perclip}, evaluate its full render on all pixels outside the hand mask ($1 - M^h_t$, marked with $^\dagger$). Its original hand-zeroed full-image metric ($33.05$\,dB nine-clip overall) yields higher values than the $26.75$\,dB SS score in \cref{tab:supp_tab1_perclip} simply because averaging over the entire image dilutes errors on the manipulated object with the surrounding Static background ($33.13$\,dB) and zeroed-out hand pixels.
\item \textbf{DeGauss~\cite{wang2025degauss}.} Both \ours and DeGauss share the same training schedule and hyperparameters (\cref{sec:supp_impl}). To avoid floating-point overflow when the deformation network predicts extreme scales, we prune foreground Gaussians whose deformed scale exceeds the diagonal of the deformation grid bounding box before rasterization in both DeGauss and \ours; without this pruning, DeGauss fails with \texttt{NaN} loss on HOI4D Video4 and EK P03\_03 (\cref{tab:supp_degauss_noprune}).
\end{itemize}

\subsection{Per-Clip Breakdown of Main-Paper Tables 1 and 2}
\label{sec:supp_perclip}

\cref{tab:supp_tab1_perclip,tab:supp_tab1_ssim_lpips} report the per-clip Semi-Static (SS), Static, and Fused reconstruction metrics across all nine benchmark clips for Tab.~1 of the main paper, along with EgoGaussian~\cite{zhang2025egogaussian}. Without requiring interaction onset or offset timestamps, \ours improves nine-clip mean SS PSNR by $+6.54$\,dB over EgoGaussian ($33.29$ vs.\ $26.75$\,dB; $+5.72$\,dB on HOI4D and $+7.57$\,dB on EPIC-KITCHENS) and Static PSNR by $+3.41$\,dB ($36.54$ vs.\ $33.13$\,dB), while its full-frame Fused PSNR ($35.80$\,dB) also exceeds EgoGaussian's non-hand PSNR ($32.63^\dagger$\,dB) by $+3.17$\,dB. On EPIC-KITCHENS, manipulated objects occupy a much smaller fraction of the image plane than in tabletop HOI4D sequences, so whole-region Static and Fused metrics are dominated by large unmanipulated background surfaces while SS metrics isolate the rearranged object regions (e.g., $+4.25$\,dB SS PSNR over DeGauss and $+8.62$\,dB over EgoGaussian on EK P32\_01). \cref{tab:supp_tab2_perclip} reports the per-clip active-foreground average precision across all test frames ($\text{mAP}$) and pooled over static-interval test frames ($\text{AP}_{\text{stat}}$) for Tab.~2 of the main paper.

\begin{table*}[t]
\centering
\scriptsize
\setlength{\tabcolsep}{2.2pt}
\resizebox{\textwidth}{!}{%
\begin{tabular}{l ccccccc}
\toprule
Clip / Summary & 3DGS~\cite{kerbl2023gs} & SpotLessSplats~\cite{sabour2024spotless} & WildGaussians~\cite{kulhanek2024wildgaussians} & NeuralDiff~\cite{tschernezki2021neuraldiff} & EgoGaussian~\cite{zhang2025egogaussian} & DeGauss~\cite{wang2025degauss} & \ours \\
\midrule
HOI4D Video1 & \textbf{28.81} / 31.90 / 25.50 & 8.88 / 35.95 / 19.31 & 22.67 / 34.61 / 23.43 & 11.33 / 17.95 / 18.18 & 27.61 / 34.48 / 33.11$^\dagger$ & 22.15 / 36.82 / 34.13 & 23.94 / \textbf{38.24} / \textbf{35.50} \\
HOI4D Video2 & 30.96 / 29.81 / 28.78 & 10.58 / 27.62 / 24.68 & 28.89 / 29.12 / 28.09 & 11.89 / 20.89 / 20.95 & 28.06 / 28.70 / 28.67$^\dagger$ & \textbf{37.07} / 31.11 / 30.98 & 36.30 / \textbf{33.75} / \textbf{33.56} \\
HOI4D Video3 & 16.93 / 28.45 / 26.46 & 9.38 / 25.94 / 22.16 & 13.40 / 27.92 / 24.84 & 11.32 / 16.30 / 16.44 & 21.38 / 29.03 / 28.92$^\dagger$ & 11.49 / 29.44 / 29.24 & \textbf{26.18} / \textbf{31.85} / \textbf{31.75} \\
HOI4D Video4 & 29.07 / 35.65 / 30.34 & 20.00 / 32.19 / 25.27 & 31.57 / 37.26 / 30.71 & 17.27 / 16.76 / 16.88 & 25.24 / 35.20 / 34.41$^\dagger$ & 28.34 / \textbf{40.12} / \textbf{38.38} & \textbf{36.85} / 38.84 / 38.01 \\
HOI4D Video5 & 24.83 / 35.52 / 32.43 & 13.76 / 34.64 / 28.93 & 24.01 / 35.87 / 32.29 & 14.23 / 19.49 / 19.56 & 25.08 / 35.58 / 35.40$^\dagger$ & 18.16 / 37.70 / 37.29 & \textbf{32.66} / \textbf{38.28} / \textbf{37.60} \\
\midrule
EK P03\_03 & 34.60 / 34.96 / 32.65 & 24.18 / 30.41 / 25.58 & 33.21 / 34.62 / 31.60 & 22.51 / 25.84 / 25.99 & 27.59 / 33.59 / 33.16$^\dagger$ & \textbf{37.02} / 35.33 / 34.85 & 35.42 / \textbf{37.61} / \textbf{36.49} \\
EK P17\_01 & 28.76 / \textbf{33.10} / 29.04 & 21.81 / 28.91 / 22.54 & 25.73 / 32.84 / 25.66 & 19.02 / 22.34 / 22.65 & 22.59 / 32.56 / 31.59$^\dagger$ & 30.19 / 30.55 / 30.39 & \textbf{30.74} / 32.85 / \textbf{32.58} \\
EK P18\_06 & 36.76 / 39.91 / 38.93 & 35.30 / 38.86 / 37.38 & 35.50 / 39.11 / 38.22 & 32.14 / 32.87 / 32.91 & 33.69 / 37.49 / 37.32$^\dagger$ & \textbf{40.26} / \textbf{42.89} / \textbf{42.73} & 39.35 / 42.00 / 41.74 \\
EK P32\_01 & 36.50 / 35.37 / 33.73 & 24.89 / 30.41 / 24.80 & 32.67 / 33.09 / 31.19 & 26.63 / 24.61 / 25.07 & 29.55 / 31.56 / 31.04$^\dagger$ & 33.92 / 33.77 / 33.54 & \textbf{38.17} / \textbf{35.45} / \textbf{34.94} \\
\midrule
HOI4D Mean & 26.12 / 32.27 / 28.70 & 12.52 / 31.27 / 24.07 & 24.11 / 32.95 / 27.87 & 13.21 / 18.28 / 18.40 & 25.47 / 32.60 / 32.10$^\dagger$ & 23.45 / 35.04 / 34.01 & \textbf{31.19} / \textbf{36.19} / \textbf{35.28} \\
EPIC-K.\ Mean & 34.15 / 35.83 / 33.59 & 26.54 / 32.15 / 27.58 & 31.78 / 34.91 / 31.67 & 25.07 / 26.41 / 26.66 & 28.35 / 33.80 / 33.28$^\dagger$ & 35.35 / 35.64 / 35.38 & \textbf{35.92} / \textbf{36.98} / \textbf{36.44} \\
All (9 clips) Mean & 29.69 / 33.85 / 30.87 & 18.75 / 31.66 / 25.63 & 27.52 / 33.82 / 29.56 & 18.48 / 21.89 / 22.07 & 26.75 / 33.13 / 32.63$^\dagger$ & 28.74 / 35.30 / 34.62 & \textbf{33.29} / \textbf{36.54} / \textbf{35.80} \\
\bottomrule
\end{tabular}%
}
\caption{\textbf{Per-clip breakdown of Tab.~1 of the main paper (SS PSNR / Static PSNR / Fused PSNR, dB), including timestamp-supervised EgoGaussian~\cite{zhang2025egogaussian}.} $^\dagger$Because EgoGaussian renders only the static background and posed rigid object without modeling hands, its third column evaluates its full render on all pixels outside the hand mask ($1 - M^h_t$), whereas all other methods are evaluated across the full frame.}
\label{tab:supp_tab1_perclip}
\end{table*}

\begin{table*}[t]
\centering
\scriptsize
\setlength{\tabcolsep}{1.8pt}
\resizebox{\textwidth}{!}{%
\begin{tabular}{l cc cc cc cc cc cc cc}
\toprule
 & \multicolumn{2}{c}{3DGS~\cite{kerbl2023gs}} & \multicolumn{2}{c}{SpotLess~\cite{sabour2024spotless}} & \multicolumn{2}{c}{WildGauss.~\cite{kulhanek2024wildgaussians}} & \multicolumn{2}{c}{NeuralDiff~\cite{tschernezki2021neuraldiff}} & \multicolumn{2}{c}{EgoGaussian~\cite{zhang2025egogaussian}} & \multicolumn{2}{c}{DeGauss~\cite{wang2025degauss}} & \multicolumn{2}{c}{\ours} \\
\cmidrule(lr){2-3}\cmidrule(lr){4-5}\cmidrule(lr){6-7}\cmidrule(lr){8-9}\cmidrule(lr){10-11}\cmidrule(lr){12-13}\cmidrule(lr){14-15}
Clip / Summary & SS & Static & SS & Static & SS & Static & SS & Static & SS & Static & SS & Static & SS & Static \\
\midrule
HOI4D Video1 & \textbf{.905}/.118 & .955/.083 & .260/.845 & .969/.086 & .766/.266 & .971/.069 & .360/.738 & .698/.481 & .900/\textbf{.114} & .967/.082 & .572/.474 & .977/.050 & .687/.280 & \textbf{.981}/\textbf{.045} \\
HOI4D Video2 & .959/.036 & .969/.120 & .137/.517 & .957/.145 & .944/.061 & .971/.118 & .165/.530 & .823/.327 & .928/.068 & .958/.139 & \textbf{.984}/\textbf{.011} & .973/.101 & .982/.014 & \textbf{.981}/\textbf{.084} \\
HOI4D Video3 & .569/.305 & .954/.105 & .143/.840 & .961/.084 & .455/.440 & .971/.064 & .205/.776 & .689/.455 & .645/.174 & .954/.110 & .326/.484 & .973/.052 & \textbf{.872}/\textbf{.067} & \textbf{.979}/\textbf{.044} \\
HOI4D Video4 & .892/.079 & .971/.130 & .503/.354 & .955/.162 & .945/.047 & .980/.104 & .515/.415 & .718/.527 & .842/.103 & .969/.145 & .692/.164 & \textbf{.984}/\textbf{.089} & \textbf{.965}/\textbf{.035} & .983/.092 \\
HOI4D Video5 & .876/.112 & .970/.074 & .226/.452 & .969/.083 & .846/.140 & .974/.068 & .269/.428 & .785/.324 & .879/.074 & .971/.081 & .637/.267 & \textbf{.979}/\textbf{.056} & \textbf{.971}/\textbf{.030} & \textbf{.979}/.057 \\
\midrule
EK P03\_03 & .960/.053 & .969/.071 & .783/.173 & .944/.122 & .956/.057 & .967/.078 & .783/.192 & .872/.252 & .887/.121 & .953/.109 & \textbf{.974}/\textbf{.043} & .971/.065 & .965/.058 & \textbf{.977}/\textbf{.061} \\
EK P17\_01 & .910/.089 & .959/.158 & .728/.172 & .944/.195 & .817/.161 & .959/.165 & .546/.353 & .816/.394 & .759/.196 & .956/.184 & .921/.072 & .956/.142 & \textbf{.934}/\textbf{.066} & \textbf{.966}/\textbf{.137} \\
EK P18\_06 & .967/.036 & .981/.089 & .907/.095 & .975/.102 & .956/.050 & .979/.094 & .926/.095 & .953/.128 & .953/.047 & .975/.106 & .978/\textbf{.027} & \textbf{.985}/\textbf{.078} & \textbf{.979}/\textbf{.027} & .984/.080 \\
EK P32\_01 & .958/\textbf{.106} & .967/.090 & .765/.310 & .942/.131 & .921/.183 & .956/.117 & .869/.254 & .865/.262 & .891/.234 & .935/.157 & .912/.141 & .959/.094 & \textbf{.963}/.114 & \textbf{.968}/\textbf{.086} \\
\midrule
HOI4D Mean & .840/.130 & .964/.102 & .254/.602 & .962/.112 & .791/.191 & .973/.084 & .303/.577 & .742/.423 & .839/.107 & .964/.111 & .642/.280 & .977/.070 & \textbf{.895}/\textbf{.085} & \textbf{.981}/\textbf{.064} \\
EPIC-K.\ Mean & .949/.071 & .969/.102 & .796/.187 & .951/.138 & .912/.113 & .965/.113 & .781/.223 & .877/.259 & .873/.149 & .955/.139 & .946/.071 & .968/.095 & \textbf{.960}/\textbf{.066} & \textbf{.974}/\textbf{.091} \\
All (9) Mean & .888/.104 & .966/.102 & .495/.418 & .957/.123 & .845/.156 & .970/.097 & .515/.420 & .802/.350 & .854/.126 & .960/.124 & .777/.187 & .973/.081 & \textbf{.924}/\textbf{.077} & \textbf{.978}/\textbf{.076} \\
\bottomrule
\end{tabular}%
}
\caption{\textbf{Per-clip SS and Static SSIM$\uparrow$ / LPIPS$\downarrow$ for all methods in Tab.~1 of the main paper and EgoGaussian~\cite{zhang2025egogaussian}.}}
\label{tab:supp_tab1_ssim_lpips}
\end{table*}

\begin{table}[t]
\centering
\scriptsize
\setlength{\tabcolsep}{3.5pt}
\begin{tabular}{l cc cc}
\toprule
 & \multicolumn{2}{c}{DeGauss~\cite{wang2025degauss}} & \multicolumn{2}{c}{\ours} \\
\cmidrule(lr){2-3}\cmidrule(lr){4-5}
Clip & mAP$\uparrow$ & $\text{AP}_{\text{stat}}\uparrow$ & mAP$\uparrow$ & $\text{AP}_{\text{stat}}\uparrow$ \\
\midrule
HOI4D Video1 & 81.3 & 39.9 & \textbf{89.9} & \textbf{57.6} \\
HOI4D Video2 & \textbf{74.7} & \textbf{74.7} & 71.8 & 62.7 \\
HOI4D Video3 & 70.4 & 49.8 & \textbf{76.0} & \textbf{71.6} \\
HOI4D Video4 & 86.6 & 87.8 & \textbf{93.7} & \textbf{97.9} \\
HOI4D Video5 & 86.1 & 79.9 & \textbf{96.1} & \textbf{98.5} \\
\midrule
EK P03\_03 & 58.0 & 19.0 & \textbf{69.0} & \textbf{82.9} \\
EK P17\_01 & 75.7 & 72.9 & \textbf{83.7} & \textbf{80.0} \\
EK P18\_06 & \textbf{81.4} & 50.3 & 77.4 & \textbf{58.3} \\
EK P32\_01 & \textbf{81.0} & 55.8 & 76.6 & \textbf{78.1} \\
\midrule
HOI4D Mean & 79.8 & 66.4 & \textbf{85.5} & \textbf{77.6} \\
EPIC-K.\ Mean & 74.0 & 49.5 & \textbf{76.7} & \textbf{74.8} \\
All (9 clips) Mean & 77.2 & 58.9 & \textbf{81.6} & \textbf{76.4} \\
\bottomrule
\end{tabular}
\caption{\textbf{Per-clip breakdown of dynamic--static decomposition ($\text{mAP}$ and $\text{AP}_{\text{stat}}$, \%) from Tab.~2 of the main paper.}}
\label{tab:supp_tab2_perclip}
\end{table}

\begin{figure*}[t]
\centering
\suppfig[width=0.80\textwidth,height=0.68\textheight,keepaspectratio]{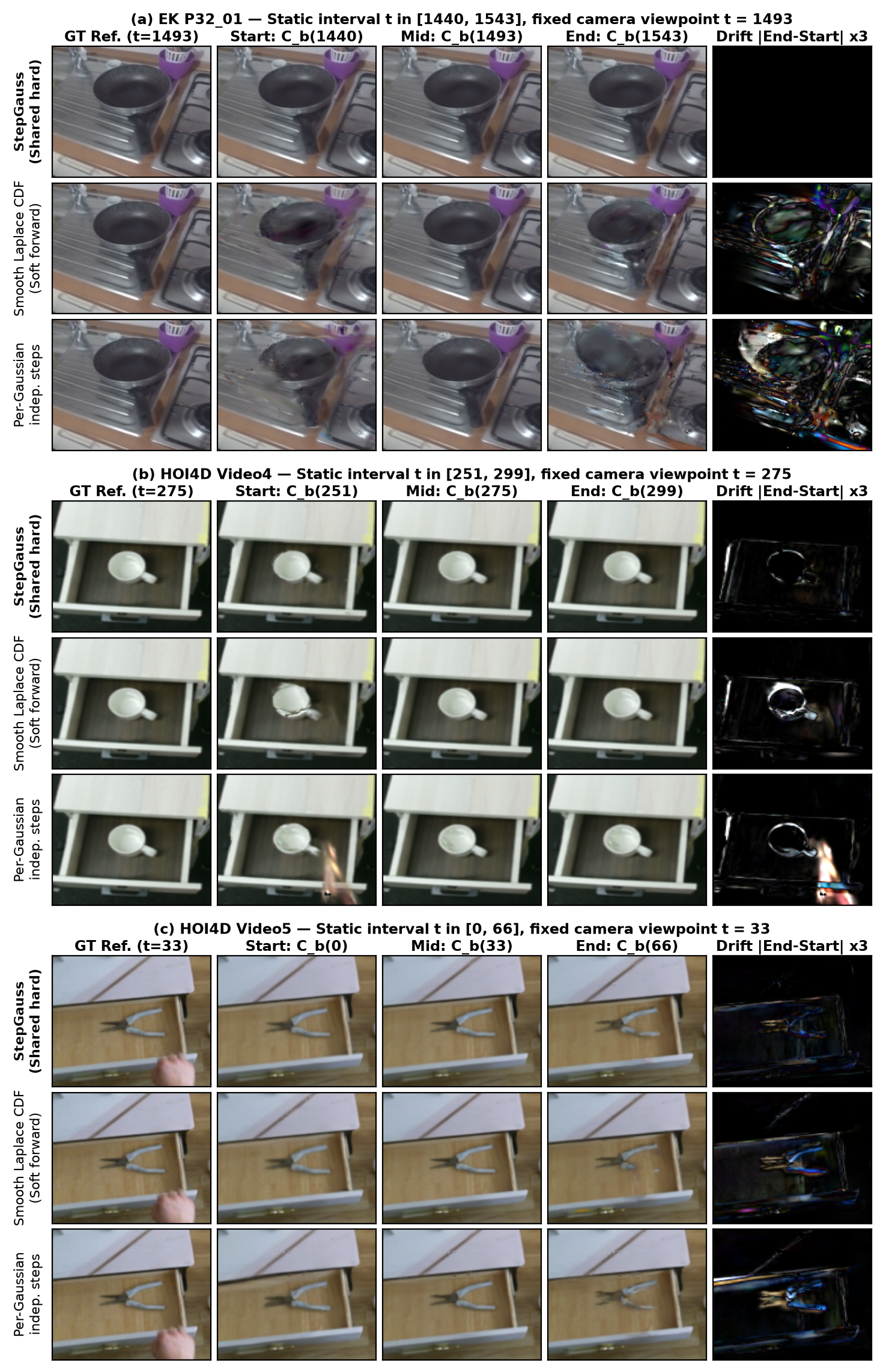}
\caption{\textbf{Fixed-camera background renders $C_b(t)$ across the start, midpoint, and end of a physical static interval comparing \ours (shared hard steps), Smooth Laplace CDF (soft forward pass), and Per-Gaussian independent steps.} In each block, the camera pose is held fixed at the interval midpoint $t_{\text{mid}}$, while the 3D background is queried at $t_{\text{start}}$, $t_{\text{mid}}$, and $t_{\text{end}}$ during which the manipulated object is completely stationary; the rightmost column shows the amplified within-interval difference $|C_b(t_{\text{end}}) - C_b(t_{\text{start}})| \times 3$. While all three representations appear sharp when evaluated at the camera's own timestamp $t = t_{\text{mid}}$ (third column), Smooth Laplace CDF and Per-Gaussian independent steps fail to maintain a coherent 3D static state across the physical static interval—dissolving the resting pan at $t=1440$ and $1543$ on EK P32\_01 (a), breaking the resting cup or leaving a ghost arm streak at $t=251$ on HOI4D Video4 (b), and prematurely fading the lower handle of the resting pliers at $t=66$ on HOI4D Video5 (c). \ours substantially suppresses within-interval drift and keeps the resting 3D object state consistent.}
\label{fig:supp_hard_vs_soft_rgb}
\end{figure*}

\section{Additional Ablation Studies}
\label{sec:supp_ablations}

\subsection{Shared Hard Steps vs.\ Smooth Opacity Modulation and Per-Gaussian Switch Boundaries}
\label{sec:supp_hard_vs_soft}

\begin{table*}[t]
\centering
\footnotesize
\setlength{\tabcolsep}{3.0pt}
\begin{tabular}{l r cccc cc}
\toprule
 & & \multicolumn{4}{c}{Per-Clip Cross-Time SS PSNR$\uparrow$ (dB) / Drift MAE$\downarrow$} & \multicolumn{2}{c}{4-Clip Mean} \\
\cmidrule(lr){3-6}\cmidrule(lr){7-8}
Temporal Opacity Basis & Switch Params & EK P32\_01 & HOI4D Video2 & HOI4D Video4 & HOI4D Video5 & PSNR$\uparrow$ & Drift MAE$\downarrow$ \\
\midrule
Smooth Laplace CDF (soft forward) & $32$ & 24.89 / 0.057 & 30.08 / 0.041 & 26.68 / 0.072 & 25.02 / 0.071 & 26.67 & 0.060 \\
Per-Gaussian indep.\ steps & $10.71\text{M}$ & 23.71 / 0.058 & 31.14 / 0.036 & 27.11 / 0.040 & 22.38 / 0.087 & 26.08 & 0.055 \\
\ours (shared hard steps) & $\mathbf{32}$ & \textbf{41.29 / 0.000} & \textbf{34.21 / 0.017} & \textbf{31.30 / 0.010} & \textbf{28.25 / 0.039} & \textbf{33.77} & \textbf{0.016} \\
\bottomrule
\end{tabular}
\caption{\textbf{Fixed-camera cross-time static-interval evaluation on the four ablation clips (corresponding to \cref{fig:supp_hard_vs_soft_rgb}).} In each annotated physical static interval $[t_{\text{start}}, t_{\text{end}}]$ (where the manipulated object is completely stationary in 3D), the camera pose is locked at the interval midpoint test frame $t_{\text{mid}}$ while the 3D background $C_b(t)$ is queried at the interval endpoints $t_{\text{start}}$ and $t_{\text{end}}$. \emph{Cross-Time SS PSNR$\uparrow$} measures the mean Semi-Static object PSNR of $C_b(t_{\text{start}})$ and $C_b(t_{\text{end}})$ against the ground-truth test image $I(t_{\text{mid}})$ at that viewpoint; \emph{Drift MAE$\downarrow$} measures the within-interval pixel $L_1$ drift $|C_b(t_{\text{end}}) - C_b(t_{\text{start}})|$ inside the resting object mask. \ours outperforms both alternatives on every clip ($+7.10$\,dB and $+7.69$\,dB mean Cross-Time SS PSNR; $3.4\times$--$3.8\times$ lower within-interval drift).}
\label{tab:supp_hard_vs_soft_quant}
\end{table*}

\ours keeps hard binary steps $s_k(t) = [t > u_k] \in \{0, 1\}$ in the forward pass while using the smooth Laplace cumulative distribution function $\bar s_k(t)$ (Eq.~(4) of the main paper) solely for backward surrogate gradients, and shares the switch times $\{u_k\}$ globally across all background Gaussians. To evaluate why both choices are required to recover coherent 3D static states—rather than using the smooth Laplace CDF $\bar s_k(t) \in (0, 1)$ directly in the forward pass (\emph{Smooth Laplace CDF}) or assigning each background Gaussian $i$ its own independent switch times $(u_{ik}, \beta_{ik})$ (\emph{Per-Gaussian indep.\ steps})—we render the intrinsic background $C_b(t)$ from a \textbf{fixed camera viewpoint} $t_{\text{cam}} = t_{\text{mid}}$ at the start ($t_{\text{start}}$), midpoint ($t_{\text{mid}}$), and end ($t_{\text{end}}$) of an annotated physical static interval (\cref{fig:supp_hard_vs_soft_rgb,tab:supp_hard_vs_soft_quant}).

Standard frame-by-frame evaluation only renders each test camera $t$ at its own timestamp $t$ (corresponding to the third column $C_b(t_{\text{mid}})$ of \cref{fig:supp_hard_vs_soft_rgb}). Because camera trajectory and timestamp $t$ are coupled one-to-one along a monocular video, evaluating only at $t = t_{\text{cam}}$ allows a time-varying model to activate Gaussians only near $t \approx t_{\text{cam}}$ and fade them out at other times within the same static interval. Locking the camera pose at $t_{\text{mid}}$ and querying the 3D background at the static-interval endpoints $t_{\text{start}}$ and $t_{\text{end}}$ against the ground-truth resting object in $I(t_{\text{mid}})$ (\cref{tab:supp_hard_vs_soft_quant}) exposes this failure quantitatively:
\begin{itemize}
\item \textbf{Smooth forward modulation overfits view-dependent residuals into time $t$.} When $\bar s_k(t) \in (0, 1)$ is used in the forward pass, the smooth functions form a continuous 1D temporal basis across the clip. Rather than shrinking $\beta_k \to 0$ to approximate discrete steps, optimization exploits continuous opacity variation to interpolate between adjacent training frames and absorb view-dependent residuals into $t$: Gaussians that reconstruct the resting object from viewpoint $t_{\text{mid}}$ fade out at $t_{\text{start}}$ and $t_{\text{end}}$ within the same physical static interval, causing four-clip mean Cross-Time SS PSNR to drop to $26.67$\,dB at $(t_{\text{start}}, t_{\text{end}})$ ($-7.10$\,dB below \ours) with $3.8\times$ higher within-interval drift ($\text{MAE}=0.060$ vs.\ $0.016$; \cref{tab:supp_hard_vs_soft_quant}). Visually, the resting pan on EK P32\_01 dissolves into blurry translucent ghosts (\cref{fig:supp_hard_vs_soft_rgb}a, $24.89$ vs.\ $41.29$\,dB), the resting cup in the drawer on HOI4D Video4 breaks apart at $t=251$ (\cref{fig:supp_hard_vs_soft_rgb}b, $26.68$ vs.\ $31.30$\,dB), and the lower handle of the resting pliers on HOI4D Video5 fades away at $t=66$ before the hand even touches it (\cref{fig:supp_hard_vs_soft_rgb}c, $25.02$ vs.\ $28.25$\,dB).
\item \textbf{Per-Gaussian independent switch boundaries break within-object coherence.} When each Gaussian optimizes its own switch times $u_{ik}$ without global sharing ($10.71\text{M}$ switch parameters vs.\ $32$ in \ours), different primitives on the same rigid surface switch at unsynchronized frames inside static intervals, dropping four-clip mean Cross-Time SS PSNR to $26.08$\,dB ($-7.69$\,dB below \ours) with $3.4\times$ higher drift ($\text{MAE}=0.055$ vs.\ $0.016$; \cref{tab:supp_hard_vs_soft_quant})—disintegrating the pan at $t=1440$ and $1543$ (\cref{fig:supp_hard_vs_soft_rgb}a, $23.71$\,dB), leaving a ghost arm streak across the drawer at $t=251$ (\cref{fig:supp_hard_vs_soft_rgb}b, $27.11$\,dB), and eroding the resting pliers at $t=66$ (\cref{fig:supp_hard_vs_soft_rgb}c, $22.38$\,dB).
\item \textbf{Globally shared hard steps enforce piecewise-constant 3D background states.} Because $s_k(t) \in \{0, 1\}$ is strictly binary in the forward pass and $\{u_k\}$ are shared across the scene, the background has zero temporal degrees of freedom between consecutive learned boundaries: all training views within each learned interval jointly constrain a single 3D Gaussian opacity state, maintaining $33.77$\,dB mean Cross-Time SS PSNR and $0.016$ drift MAE across the static intervals (\cref{tab:supp_hard_vs_soft_quant}).
\end{itemize}

\subsection{Learned vs.\ Fixed Uniform and Parser Contact-Derived Switch Boundaries}
\label{sec:supp_switch_times}

\begin{table*}[t]
\centering
\footnotesize
\setlength{\tabcolsep}{6.0pt}
\begin{tabular}{ll ccc}
\toprule
Dataset / Setting & Boundary Placement & PSNR$\uparrow$ & SSIM$\uparrow$ & LPIPS$\downarrow$ \\
\midrule
\multirow{2}{*}{HOI4D (5 clips, $K{=}16$)}
 & Fixed uniform ($u_k = (k{+}0.5)/16$) & 30.69 & 0.877 & 0.102 \\
 & \ours (Learned $u_k$) & \textbf{31.19} & \textbf{0.895} & \textbf{0.085} \\
\midrule
\multirow{2}{*}{EPIC-KITCHENS (4 clips, $K{=}16$)}
 & Fixed uniform ($u_k = (k{+}0.5)/16$) & 35.63 & 0.948 & 0.082 \\
 & \ours (Learned $u_k$) & \textbf{35.92} & \textbf{0.960} & \textbf{0.066} \\
\midrule
\multirow{2}{*}{All (9 clips, $K{=}16$)}
 & Fixed uniform ($u_k = (k{+}0.5)/16$) & 32.88 & 0.909 & 0.093 \\
 & \ours (Learned $u_k$) & \textbf{33.29} & \textbf{0.924} & \textbf{0.077} \\
\midrule
\multirow{2}{*}{Ablation clips (4 clips, $K{=}8$)}
 & Fixed uniform ($u_k = (k{+}0.5)/8$) & 34.63 & 0.951 & 0.055 \\
 & \ours (Learned $u_k$, $K{=}8$) & \textbf{35.11} & \textbf{0.955} & \textbf{0.053} \\
\bottomrule
\end{tabular}
\caption{\textbf{Semi-Static (SS) comparison of learned vs.\ fixed uniform switch boundaries at $K=16$ (all nine benchmark clips) and at a coarser budget $K=8$ (four ablation clips).} Learning $u_k$ improves Semi-Static (SS) PSNR, SSIM, and LPIPS across both datasets at $K=16$ and at $K=8$.}
\label{tab:supp_fixed_vs_learned_9clip}
\end{table*}

\begin{figure*}[t]
\centering
\suppfig[width=0.84\textwidth]{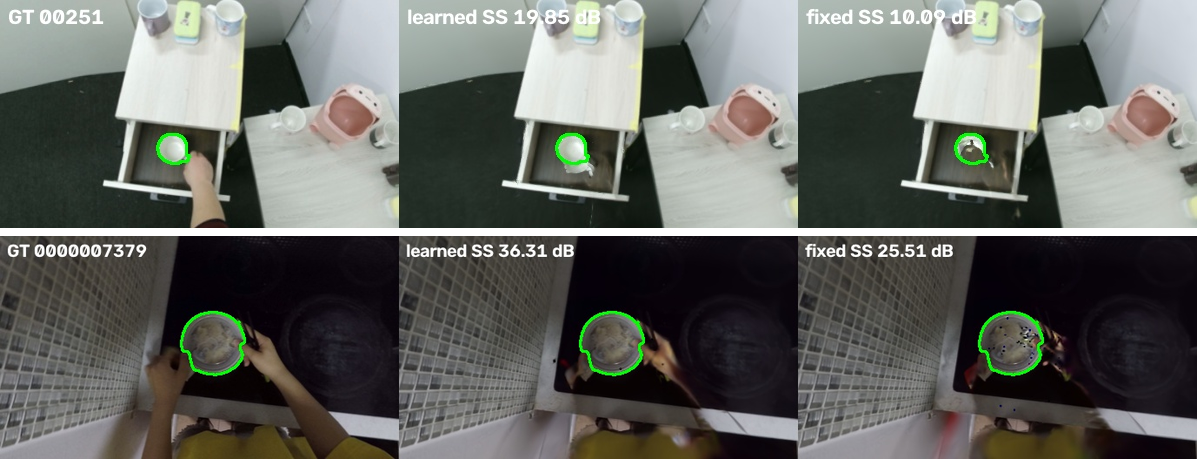}
\caption{\textbf{Qualitative comparison of learned ($K=16$) vs.\ fixed uniform ($K=16$) step boundaries on post-interaction static test frames.} Left: ground-truth test frame with the Semi-Static (SS) object outlined in green. Middle: \ours with learned boundaries. Right: fixed uniform boundaries. Top (HOI4D Video4, frame $251$, just after the cup is placed into the drawer): the nearest fixed boundary lies at frame $252.3$ and has not yet switched, leaving a dark translucent ghost in the drawer ($10.09$\,dB SS PSNR), whereas a learned boundary at frame $249.3$ switches on time and reconstructs the cup ($19.85$\,dB). Bottom (EK P17\_01, frame $7379$): fixed uniform boundaries leave black voids across the resting bowl ($25.51$\,dB vs.\ $36.31$\,dB for learned boundaries).}
\label{fig:supp_fixed_vs_learned_qual}
\end{figure*}

\begin{table*}[t]
\centering
\footnotesize
\setlength{\tabcolsep}{5.0pt}
\begin{tabular}{l ccc cc c}
\toprule
 & \multicolumn{3}{c}{Semi-Static (SS) Mean} & \multicolumn{2}{c}{Static Region Mean} & Fused Mean \\
\cmidrule(lr){2-4}\cmidrule(lr){5-6}\cmidrule(lr){7-7}
Partition Boundaries (All 9 Clips) & PSNR$\uparrow$ & SSIM$\uparrow$ & LPIPS$\downarrow$ & PSNR$\uparrow$ & LPIPS$\downarrow$ & PSNR$\uparrow$ \\
\midrule
Contact-derived (fixed at parser contact transitions) & 30.67 & 0.831 & 0.157 & 36.26 & 0.078 & 35.66 \\
\ours (Learned $u_k$, $K=16$) & \textbf{33.29} & \textbf{0.924} & \textbf{0.077} & \textbf{36.54} & \textbf{0.076} & \textbf{35.80} \\
\bottomrule
\end{tabular}
\caption{\textbf{Nine-clip mean comparison of learned switch boundaries ($K=16$) against boundaries fixed at InterFormer contact-signal transitions across all nine benchmark clips.} Optimizing switch boundaries end-to-end outperforms raw contact-derived boundaries across all aggregate Semi-Static ($+2.62$\,dB PSNR, $+0.093$ SSIM, $-0.080$ LPIPS), Static ($+0.28$\,dB), and Fused ($+0.14$\,dB) metrics.}
\label{tab:supp_switch_times}
\end{table*}

\begin{figure*}[t]
\centering
\suppfig[width=0.86\textwidth]{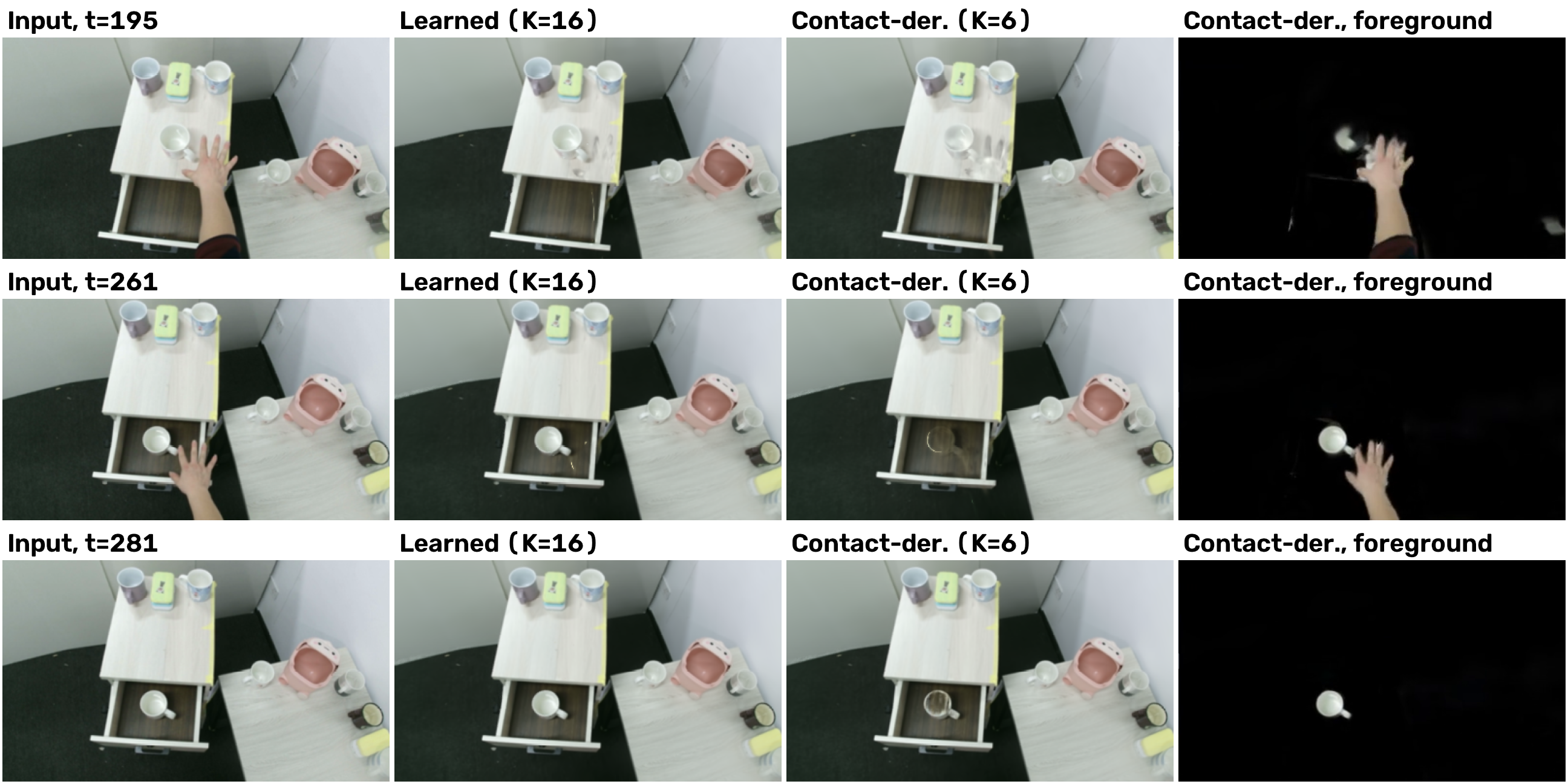}
\caption{\textbf{Failure mode of contact-derived fixed boundaries on HOI4D Video4 (test frames inside annotated static intervals).} Columns two and three show the rendered background $L_t \odot C_b(t)$ for \ours (Learned, $K=16$) and Contact-derived ($K=6$); the fourth column shows the foreground render $P_f C_f$ of the Contact-derived run. Because physical hand--object contact begins before the object moves and ends after the object comes to rest, each contact interval is wider than the true object-motion interval: at $t=195$, a boundary triggered at frame $189$ when the hand first touches the resting cup prematurely fades the cup from the background ($29.3$ vs.\ $42.8$\,dB SS PSNR). Between placement ($t=251$) and delayed contact release ($t=267$), the cup rests in the drawer while still inside the active contact interval, forcing the foreground branch to reconstruct the resting cup ($t=261$, $6.5$ vs.\ $32.7$\,dB); once the foreground learns to render the static cup at that location, it continues rendering the cup even after contact release ($t=281$, rightmost column), leaving only a faint outline in the background ($9.4$ vs.\ $37.6$\,dB).}
\label{fig:supp_switch_times}
\end{figure*}

\ours models background opacity changes through $K=16$ unit steps $H(t - u_k)$ whose switch times $u_k$ are optimized end-to-end via photometric gradients (Eqs.~(3)--(4) of the main paper). A natural question is whether $u_k$ needs to be learned at all, or whether switch boundaries can simply be fixed on a uniform temporal grid ($u_k = (k+0.5)/K$) or placed directly at the contact onset and offset frames predicted by the hand--object parser InterFormer~\cite{su2026interformer}. We evaluate both alternatives across all nine benchmark clips below.

\paragraph{Learned vs.\ fixed uniform switch boundaries.}
\cref{tab:supp_fixed_vs_learned_9clip} compares \ours with learned boundaries against a matched fixed uniform control ($u_k = (k+0.5)/K$ held fixed throughout training). At $K=16$ across all nine benchmark clips, learning $u_k$ consistently improves Semi-Static (SS) reconstruction on both datasets—SS PSNR rises by $+0.50$\,dB on HOI4D ($30.69 \to 31.19$\,dB) and $+0.29$\,dB on EPIC-KITCHENS ($35.63 \to 35.92$\,dB), while nine-clip mean SS SSIM improves from $0.909$ to $0.924$ and SS LPIPS improves from $0.093$ to $0.077$. When the step budget is halved to $K=8$ on the four ablation clips (doubling the spacing between uniform grid points), four-clip mean SS PSNR improves by $+0.48$\,dB ($34.63 \to 35.11$\,dB), SS SSIM from $0.951$ to $0.955$, and SS LPIPS from $0.055$ to $0.053$. \cref{fig:supp_fixed_vs_learned_qual} illustrates why fixed uniform grids degrade near rearrangement transitions: when an interaction finishes between two fixed grid points, the background remains locked in its pre-interaction state until the next uniform boundary arrives, rendering the newly placed cup in the drawer as a dark translucent ghost on HOI4D Video4 ($10.09$ vs.\ $19.85$\,dB SS PSNR) and leaving black interior voids across the resting bowl on EK P17\_01 ($25.51$ vs.\ $36.31$\,dB).

\paragraph{Learned vs.\ parser contact-derived switch boundaries across all nine clips.}
To test whether switch times can instead be read directly from InterFormer's per-frame contact predictions, we evaluate a \emph{Contact-derived (fixed)} variant across all nine benchmark clips (\cref{tab:supp_switch_times}): a training frame is marked as in contact whenever its InterFormer prediction contains any contacted-object pixel, and a fixed switch boundary is placed midway between every pair of consecutive training frames where the binary contact state changes. Because the schedule is dictated directly by the 2D contact signal, it alters both the boundary count and placement relative to learned $K=16$.

Across all nine benchmark clips (\cref{tab:supp_switch_times}), fixing partition boundaries at parser contact transitions reduces nine-clip mean SS PSNR by $-2.62$\,dB ($30.67$ vs.\ $33.29$\,dB), SS SSIM by $-0.093$ ($0.831$ vs.\ $0.924$), and more than doubles SS LPIPS ($0.157$ vs.\ $0.077$), while also trailing \ours in nine-clip Static PSNR ($36.26$ vs.\ $36.54$\,dB) and Fused PSNR ($35.66$ vs.\ $35.80$\,dB). The contact-derived schedule suffers because 2D contact predictions can be triggered by secondary or persistent hand--object contact or flicker across frames, and physical hand--object contact begins before an object starts moving and ends only after the placed object has already come to rest, causing contact intervals to spill into adjacent physical static intervals. On HOI4D Video4 (\cref{fig:supp_switch_times}), early contact onset at frame $189$ prematurely fades the still-resting cup from the background at $t=195$, while delayed contact release at frame $267$ ($16$ frames after the cup comes to rest in the drawer at frame $251$) leaves frames $251$--$267$ inside the active contact interval; the foreground branch fits the resting cup during those frames and continues rendering it at $t=281$, while the background retains only a faint outline (reducing Video4 SS PSNR from $36.85$ to $29.17$\,dB). Optimizing $u_k$ via photometric supervision avoids tying state transitions directly to noisy 2D contact onset and offset frames.

\subsection{Same-Supervision Static-Interval Decomposition Across Table 3 Ablations}
\label{sec:supp_ablation_ap}

\begin{table}[t]
\centering
\footnotesize
\setlength{\tabcolsep}{4.5pt}
\begin{tabular}{l ccc cc}
\toprule
 & \multicolumn{3}{c}{Semi-Static (SS)} & \multicolumn{2}{c}{Decomp.\ (\%)} \\
\cmidrule(lr){2-4}\cmidrule(lr){5-6}
Variant & PSNR$\uparrow$ & SSIM$\uparrow$ & LPIPS$\downarrow$ & $\text{AP}_{\text{stat}}\uparrow$ & $\bar{P}_f^{\text{SS}}\downarrow$ \\
\midrule
w/o opacity steps & 29.84 & 0.835 & 0.136 & 68.0 & 28.2 \\
w/o contact gate & 33.89 & 0.921 & 0.088 & 66.9 & 10.5 \\
w/o hand exclusion & 35.63 & 0.964 & 0.052 & 84.1 & 4.8 \\
World-frame fg.\ & 35.00 & 0.954 & 0.054 & 70.9 & 9.7 \\
\ours (Full) & \textbf{36.00} & \textbf{0.970} & \textbf{0.048} & \textbf{84.3} & \textbf{2.7} \\
\bottomrule
\end{tabular}
\caption{\textbf{Semi-Static (SS) reconstruction and static-interval decomposition metrics for all ablations in Tab.~3 of the main paper on the four ablation clips (HOI4D Video2, Video4, Video5 and EPIC-KITCHENS P32\_01).} $\text{AP}_{\text{stat}}\uparrow$ is the foreground average precision pooled over all static-interval test frames; $\bar{P}_f^{\text{SS}}\downarrow$ is the mean foreground composition weight $P_f$ assigned to the resting manipulated object across all static-interval test frames (lower means the resting object is more cleanly assigned to the background $\G_b$).}
\label{tab:supp_ablation_ap}
\end{table}

In Tab.~3 of the main paper, \emph{w/o opacity steps} keeps all background opacity increments at zero ($\Delta_{ik} = 0$) while retaining the camera-frame deformable foreground $\G_d$, 2D parser supervision $\mathcal{L}_{\mathrm{label}}$ from InterFormer~\cite{su2026interformer} (Eq.~(5) of the main paper), and hand exclusion ($p^h_i > 0.5$). It therefore serves directly as a matched-parser-supervision time-invariant baseline (a static background equipped with the exact same camera-frame foreground, parser hand pruning, and semantic lifting as \ours). We evaluate all five variants from Tab.~3 on static-interval decomposition (\cref{tab:supp_ablation_ap}): pooled static-interval $\text{AP}_{\text{stat}}\uparrow$ (under the protocol of Tab.~2 of the main paper) and the mean false-positive foreground composition weight $\bar{P}_f^{\text{SS}}\downarrow$ inside the resting Semi-Static object mask:
\begin{itemize}
\item \textbf{Opacity steps ($\Delta_{ik}$) vs.\ parser-supervised static background.} Even with full InterFormer hand exclusion and label supervision, \emph{w/o opacity steps} reaches only $29.84$\,dB SS PSNR and $68.0\%$ $\text{AP}_{\text{stat}}$, with $\bar{P}_f^{\text{SS}} = 28.2\%$ of the resting object falsely absorbed into the foreground layer, because a time-invariant background cannot represent relocated objects and forces the foreground stream to remain active on resting objects. Adding opacity steps in \ours (Full) increases four-clip mean SS PSNR by $+6.16$\,dB ($29.84$ to $36.00$\,dB), raises $\text{AP}_{\text{stat}}$ by $+16.3$ percentage points ($68.0\%$ to $84.3\%$), and reduces resting-object foreground leakage $\bar{P}_f^{\text{SS}}$ by $10.3\times$ ($28.2\%$ to $2.7\%$, assigning $97.3\%$ of the resting object to the background), confirming that the semi-static reconstruction and static-interval decomposition gains come from the temporal opacity steps rather than parser masks alone.
\item \textbf{Object contact gate ($g_i = \operatorname{sg}(p^o_i)$).} Removing the gate ($g_i = 1$) reduces four-clip mean $\text{AP}_{\text{stat}}$ by $17.4$ percentage points ($84.3\%$ to $66.9\%$), increases resting-object foreground leakage $\bar{P}_f^{\text{SS}}$ nearly fourfold ($2.7\%$ to $10.5\%$), and lowers SS PSNR by $2.11$\,dB ($36.00$ to $33.89$\,dB). Across all nine benchmark checkpoints, only $5.1\%$ of background Gaussians learn high object probability ($p^o_i > 0.5$), yet those $5.1\%$ of primitives carry $84.2\%$ of the total temporal opacity variation $\sum_i (\max_t \alpha_i(t) - \min_t \alpha_i(t))$ across the scene ($77.2\%$ on the four ablation clips), whereas without the gate on the four ablation clips, $p^o_i > 0.5$ primitives carry only $2.1\%$ of the opacity variation and $144\text{k}$--$236\text{k}$ unmanipulated background Gaussians per clip undergo spurious opacity changes.
\item \textbf{Camera-frame deformable foreground ($\G_d$).} Using a world-frame deformable foreground reduces four-clip mean $\text{AP}_{\text{stat}}$ by $13.4$ percentage points ($84.3\%$ to $70.9\%$), increases resting-object foreground leakage $\bar{P}_f^{\text{SS}}$ from $2.7\%$ to $9.7\%$, and lowers SS PSNR by $1.00$\,dB ($36.00$ to $35.00$\,dB).
\item \textbf{Hand exclusion ($p^h_i > 0.5$).} Removing hand exclusion lowers SS PSNR by $0.37$\,dB ($36.00$ to $35.63$\,dB), increases resting-object foreground leakage $\bar{P}_f^{\text{SS}}$ from $2.7\%$ to $4.8\%$, and reduces active-foreground assignment on hands and moving objects from $83.8\%$ to $78.5\%$ as unpruned background Gaussians behind hands compete with the foreground branch.
\end{itemize}

\section{Temporally Blocked Contiguous-Gap Hold-Out Evaluation}
\label{sec:supp_block_holdout}

\begin{table*}[t]
\centering
\footnotesize
\setlength{\tabcolsep}{5.0pt}
\begin{tabular}{l ccc c c cc}
\toprule
 & \multicolumn{3}{c}{Semi-Static (SS)} & Static & Fused & \multicolumn{2}{c}{Decomp.\ (\%)} \\
\cmidrule(lr){2-4}\cmidrule(lr){5-5}\cmidrule(lr){6-6}\cmidrule(lr){7-8}
Clip / Method & PSNR$\uparrow$ & SSIM$\uparrow$ & LPIPS$\downarrow$ & PSNR$\uparrow$ & PSNR$\uparrow$ & mAP$\uparrow$ & $\text{AP}_{\text{stat}}\uparrow$ \\
\midrule
HOI4D Video2 --- DeGauss & 34.18 & \textbf{0.978} & \textbf{0.018} & 25.43 & 25.03 & 28.7 & 27.4 \\
HOI4D Video2 --- \ours & \textbf{34.53} & 0.975 & \textbf{0.018} & \textbf{27.17} & \textbf{26.52} & \textbf{62.5} & \textbf{51.1} \\
\midrule
HOI4D Video4 --- DeGauss & 22.21 & 0.605 & 0.247 & 32.19 & 29.34 & 43.8 & 42.7 \\
HOI4D Video4 --- \ours & \textbf{33.32} & \textbf{0.947} & \textbf{0.029} & \textbf{33.14} & \textbf{31.04} & \textbf{71.6} & \textbf{76.7} \\
\midrule
HOI4D Video5 --- DeGauss & 17.20 & 0.508 & 0.325 & 33.68 & 31.21 & 47.7 & 33.6 \\
HOI4D Video5 --- \ours & \textbf{25.67} & \textbf{0.892} & \textbf{0.077} & \textbf{33.88} & \textbf{31.89} & \textbf{67.3} & \textbf{67.4} \\
\midrule
EK P32\_01 --- DeGauss & 22.58 & 0.720 & \textbf{0.337} & 21.54 & 19.68 & 51.3 & --- \\
EK P32\_01 --- \ours & \textbf{24.82} & \textbf{0.745} & 0.348 & \textbf{22.93} & \textbf{20.85} & \textbf{54.5} & --- \\
\midrule
4-Clip Mean --- DeGauss & 24.04 & 0.703 & 0.232 & 28.21 & 26.31 & 42.9 & 34.6$^\dagger$ \\
4-Clip Mean --- \ours & \textbf{29.58} & \textbf{0.890} & \textbf{0.118} & \textbf{29.28} & \textbf{27.58} & \textbf{64.0} & \textbf{65.1}$^\dagger$ \\
$\Delta$ (\ours $-$ DeGauss) & \textbf{+5.54} & \textbf{+0.187} & \textbf{$-0.114$} & \textbf{+1.07} & \textbf{+1.26} & \textbf{+21.1} & \textbf{+30.5}$^\dagger$ \\
\bottomrule
\end{tabular}
\caption{\textbf{Temporally blocked contiguous-gap hold-out evaluation (middle $30\%$ contiguous frames of every segment held out).} \ours outperforms DeGauss across all aggregate reconstruction and decomposition metrics. $^\dagger$EK P32\_01's held-out static blocks contain zero hand pixels, so $\text{AP}_{\text{stat}}$ mean is computed over the three HOI4D clips.}
\label{tab:supp_block_holdout}
\end{table*}

Because the standard even/odd benchmark split places every test frame within $\Delta t = 1$ frame of its nearest training frame, we construct a harder temporally blocked split on the four ablation clips (HOI4D Video2, Video4, Video5 and EPIC-KITCHENS P32\_01) by holding out the contiguous middle $30\%$ of frames from every annotated static and interaction segment ($90$--$116$ held-out frames per clip; median temporal gap $\Delta t = 5$--$10$ frames, maximum $12$--$28$ frames). Both methods use the shared GLOMAP camera calibration (\cref{sec:supp_detailed}), with all held-out blocks excluded from training.

\cref{tab:supp_block_holdout} shows that \ours's advantage over DeGauss holds—and in decomposition quality widens—under contiguous temporal and viewpoint gaps: \ours outperforms DeGauss across every four-clip aggregate metric ($+5.54$\,dB SS PSNR, $+0.187$ SS SSIM, $-0.114$ SS LPIPS, $+1.07$\,dB Static PSNR, $+1.26$\,dB Fused PSNR, $+21.1$ points mAP, and $+30.5$ points HOI4D $\text{AP}_{\text{stat}}$).

\raggedbottom
\section{Implementation Details}
\label{sec:supp_impl}

\paragraph{Optimization and hyperparameters.}
All clips are trained in two stages: a $1{,}000$-iteration coarse stage (with background opacity steps disabled) followed by a $60{,}000$-iteration fine stage with batch size $2$. Both \ours and DeGauss~\cite{wang2025degauss} share the same iteration schedule, batch size, densification schedule, loss weights, and HexPlane backbone configuration (with temporal resolution set to half the training frame count per clip, following DeGauss). Step parameters $(u_k, \beta_k)$ are uniformly initialized with $K=16$ and $\beta_k = 0.3$, and optimized with learning rate $5\times 10^{-4}$; background opacity and semantic label logits use learning rate $0.05$, and the semantic label loss weight ($\mathcal{L}_{\mathrm{label}}$, Eq.~(5)) is $1.0$. Densification runs every $100$ iterations until iteration $48{,}000$, and opacity pruning runs every $300$ iterations with threshold $0.015$. On a single RTX 4090\,D GPU, training takes roughly $67$\,min per clip for \ours and $73$\,min for DeGauss. For NeuralDiff~\cite{tschernezki2021neuraldiff}, we train the official implementation for $10$ epochs per clip following the original paper and evaluate its static background branch in Tab.~1.

\paragraph{Peak-opacity pruning and camera-frame initialization.}
With the switch times sorted in ascending order by permutation $\pi$ ($0 \le u_{\pi(1)} \le \dots \le u_{\pi(K)} \le 1$), background pruning evaluates each Gaussian's peak opacity over the $K+1$ induced intervals:
\begin{equation}
\ell^{\max}_i = \max_{0 \le m \le K} \Big(\ell_{i,0} + \sum_{j=1}^{m} g_i \Delta_{i,\pi(j)}\Big),
\label{eq:supp_max_logit}
\end{equation}
pruning Gaussian $i$ when $\sigma(\ell^{\max}_i) < 0.015$. The camera-frame deformable foreground $\G_d$ is initialized uniformly inside the camera-coordinate bounding box of the visible SfM points, augmented with the camera origin $(0,0,0)$.

\paragraph{Regional evaluation metrics.}
Following EPIC Fields~\cite{tschernezki2023epicfields} and DeGauss~\cite{wang2025degauss}, we evaluate scene decomposition via: (i) background-only renders $L_t \odot C_b(t)$ on the \emph{Semi-Static (SS)} and \emph{Static} regions; (ii) the \emph{Fused} view, which composites $\G_d$ and $\G_b$ inside the hand/object mask while evaluating $\G_b$ alone outside the mask; and (iii) pixel-wise foreground decomposition AP ($\text{mAP}$ and $\text{AP}_{\text{stat}}$ in Tab.~2). For any binary evaluation region $M$ (SS or Static), per-frame regional PSNR is computed as $-10 \log_{10}(\frac{1}{3|M|} \sum_{p \in M} \|\hat I(p) - I(p)\|_2^2)$ over frames with $|M|>0$, and regional SSIM~\cite{wang2004ssim} and VGG LPIPS~\cite{zhang2018lpips} are averaged over $M$ after setting pixels outside $M$ to ground truth.

\end{document}